\pdfoutput=1

\documentclass[letterpaper]{article}

\usepackage[utf8]{inputenc}
\usepackage[T1]{fontenc}
\usepackage{microtype}
\usepackage{graphicx}
\usepackage{pifont}
\usepackage{subcaption}
\usepackage{booktabs}
\usepackage{multirow}
\usepackage[table]{xcolor}
\usepackage{tabularx}
\definecolor{TableHead}{HTML}{FFFFFF}
\definecolor{TableStripe}{HTML}{FFFFFF}
\definecolor{TableFocus}{HTML}{E3EFFF}
\newcolumntype{L}{>{\raggedright\arraybackslash}X}
\newcolumntype{C}[1]{>{\centering\arraybackslash}p{#1}}
\newcolumntype{R}[1]{>{\raggedleft\arraybackslash}p{#1}}
\usepackage{enumitem}
\usepackage[hyperfootnotes=false]{hyperref}

\usepackage[preprint]{icml2027}

\usepackage{amsmath}
\usepackage{amssymb}
\usepackage{mathtools}
\usepackage{amsthm}

\newcounter{observation}[subsection]
\newcommand{\observation}[1]{%
  \stepcounter{observation}%
  \textbf{\textit{Obs.~\ding{\numexpr181+\value{observation}\relax}~#1}}}

\icmltitlerunning{Do We Really Need Video Pretraining for Learning Latent Actions?}

\begin{document}

\twocolumn[
\icmltitle{Do We Really Need Video Pretraining for Learning Latent Actions?}

\icmlsetsymbol{equal}{*}
\icmlsetsymbol{corr}{$\dagger$}

\begin{icmlauthorlist}
\icmlauthor{Yuejia Li}{ucb}
\icmlauthor{Yiyang Gu}{bza}
\icmlauthor{Xiao Luo}{uwm,corr}
\end{icmlauthorlist}

\vskip 0.06in
\begin{center}
\textsuperscript{1}University of California, Berkeley \quad
\textsuperscript{2}Beijing Zhongguancun Academy \quad
\textsuperscript{3}University of Wisconsin--Madison
\end{center}

\icmlaffiliation{ucb}{University of California, Berkeley}
\icmlaffiliation{bza}{Beijing Zhongguancun Academy}
\icmlaffiliation{uwm}{University of Wisconsin--Madison}
\icmlcorrespondingauthor{Yuejia Li}{yuejiali@berkeley.edu}

\icmlkeywords{Latent Actions, World Models, Self-Supervised Pretraining, Visual Foundation Models, Disentangled Representations, Action Prediction}

\vskip 0.22in
]

\printAffiliationsAndNotice{\textsuperscript{$\dagger$}Corresponding author.}

\begin{abstract}
When learning latent actions from unlabeled video with OnlyAct, the image encoder DINOv2-L trails the video encoder V-JEPA~2. We narrow this gap by preserving motion across views and predicting optical flow and relative depth changes. A single branch already captures most of the DINOv2-L gain. We introduce \emph{State-Motion Disentanglement} to improve both encoders further. The motion branch predicts flow and depth changes from the difference between features computed in opposite frame orders. The state branch matches the same transition across backgrounds using forward features. Inference requires only two RGB frames. Across 12 datasets, our full method closes 90.2\% of the gap in mean $R^2$ between DINOv2-L and V-JEPA~2. Swapping the motion branch between opposing actions usually changes the predicted arm direction even when gripper labels match. When source and target motions conflict, our method improves motion transfer accuracy over OnlyAct by 46.3 percentage points for DINOv2-L and 5.1 for V-JEPA~2.
\end{abstract}

\section{Introduction}

Interactive world models and robot policies rely on action-conditioned transitions to predict future observations and plan behavior~\citep{adaworld2025,dreamdojo,ye2025lapa,bu2025univla}, yet large-scale videos rarely include action labels. \emph{Latent action learning} infers a compact action vector directly from consecutive frames without action supervision~\citep{ilpo,schmidt2024lapo,bruce2024genie}, turning unlabeled video into controllable generation and policy learning~\citep{bco,vpt}.

\begin{figure*}[t]
    \centering
    \includegraphics[width=\textwidth]{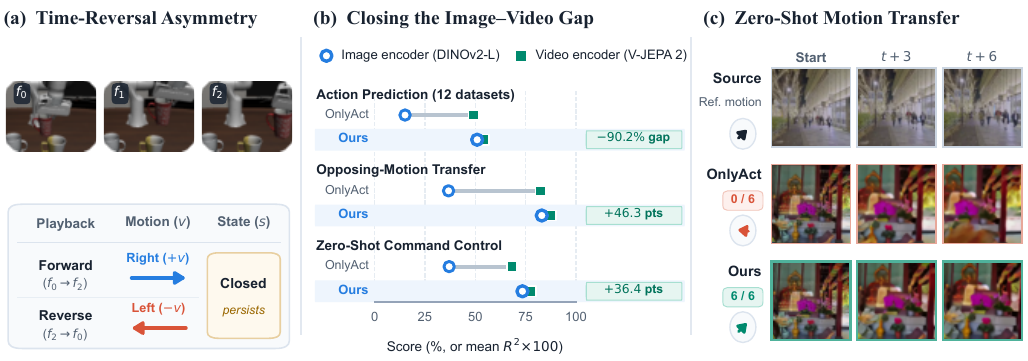}
    \caption{\textbf{Motivation and main results.}
    \textbf{(a)} Reversing playback order flips directional motion while persistent state remains unchanged.
    \textbf{(b)} Our full method closes 90.2\% of the image--video $R^2$ gap across 12 datasets and boosts opposing-motion transfer and zero-shot command control (Tables~\ref{tab:trifecta}, \ref{tab:encoder_transfer}, and~\ref{tab:follow}).
    \textbf{(c)} Zero-shot opposing-motion transfer with an adapted image encoder on SpatialVID: OnlyAct drifts with the target (0/6), whereas ours follows the source (6/6).}
    \label{fig:frame_order}
\end{figure*}

Video pretraining~\citep{tong2022videomae,bardes2024vjepa,assran2025vjepa2} exposes encoders to motion before they learn to infer actions. Image encoders~\citep{caron2021dino,he2022mae,oquab2024dinov2} learn spatial structure from still images and already support robot control~\citep{mvp,vc1} and world-model planning~\citep{zhou2024dinowm}. Yet when we adapt both encoders with OnlyAct~\citep{onlyact2026}, DINOv2-L trails V-JEPA~2 by 0.340 in mean $R^2$ across 12 datasets (Figure~\ref{fig:frame_order}b). How much of this gap can we close by changing what the image encoder learns during adaptation?

Next-frame prediction~\citep{schmidt2024lapo,bruce2024genie,adaworld2025} can encode background appearance alongside the action~\citep{failure}. OnlyAct~\citep{onlyact2026} changes the background and trains the encoder to match the two views. During a camera pan, however, the moving background tells us which way the camera turns. We preserve this cue by moving a texture with the optical flow and downweighting negative pairs that repeat the same motion. We also train the encoder to predict flow and relative depth changes. With these changes, a single branch already captures most of the DINOv2-L improvement over OnlyAct (Table~\ref{tab:ablation}).

Consider a robot carrying a mug to the right (Figure~\ref{fig:frame_order}a). Reversing the frames changes the direction of travel, but the gripper stays closed. In \emph{State-Motion Disentanglement}, we subtract features computed in opposite frame orders so that the motion vector changes sign. We train this branch to predict flow and depth changes. The state branch keeps the forward features and must match the two views on its own. This design improves action prediction on both encoders and lets us change the motion while holding the state vector fixed.

\begin{itemize}[leftmargin=1.15em,itemsep=1pt,parsep=0pt,topsep=1.5pt]
    \item \textbf{Image and video pretraining.} Our full method closes 90.2\% of the gap in mean $R^2$ between DINOv2-L and V-JEPA~2 under OnlyAct (Table~\ref{tab:trifecta}).
    \item \textbf{State-Motion Disentanglement.} The state branch better predicts gripper labels. Swapping the motion branch usually changes the predicted and generated arm direction to match the motion source (Tables~\ref{tab:ablation}--\ref{tab:parts}, \ref{tab:swap_video}).
    \item \textbf{Scaling and transfer.} Larger image encoders and more training video improve action prediction. The method also improves a vision-language encoder and gives both image and video encoders better motion transfer and zero-shot command following (Figure~\ref{fig:scaling}, Tables~\ref{tab:encoder_transfer}--\ref{tab:follow}, \ref{tab:perds_cross}).
\end{itemize}

\section{Related Work}

\paragraph{Visual pretraining and latent action learning.}
Image encoders learn visual features from augmented views~\citep{caron2021dino,oquab2024dinov2}, masked patches~\citep{he2022mae,ijepa} or captions~\citep{radford2021clip}, whereas video encoders leverage multiple frame rates~\citep{slowfast}, space-time attention~\citep{timesformer}, and masked pixel or feature prediction~\citep{tong2022videomae,videomae2,bardes2024vjepa,assran2025vjepa2}; human videos further support robot policy learning~\citep{r3m,vip,voltron}. World models use action representations to predict future states for planning~\citep{worldmodels,planet,dreamer} and interactive video generation~\citep{yang2024unisim,zhu2024irasim,game}, such as DINO-WM~\citep{zhou2024dinowm} and VFMF~\citep{vfmf}. When action labels are absent, next-frame or future-feature prediction teaches an encoder to infer latent actions, as in LAPO~\citep{schmidt2024lapo}, Genie~\citep{bruce2024genie}, and ReLAP~\citep{relap}. We adapt pretrained image and video encoders on the same unlabeled frame pairs and supervise motion directly with flow and depth changes.

\begin{figure*}[t]
    \centering
    \includegraphics[width=\textwidth]{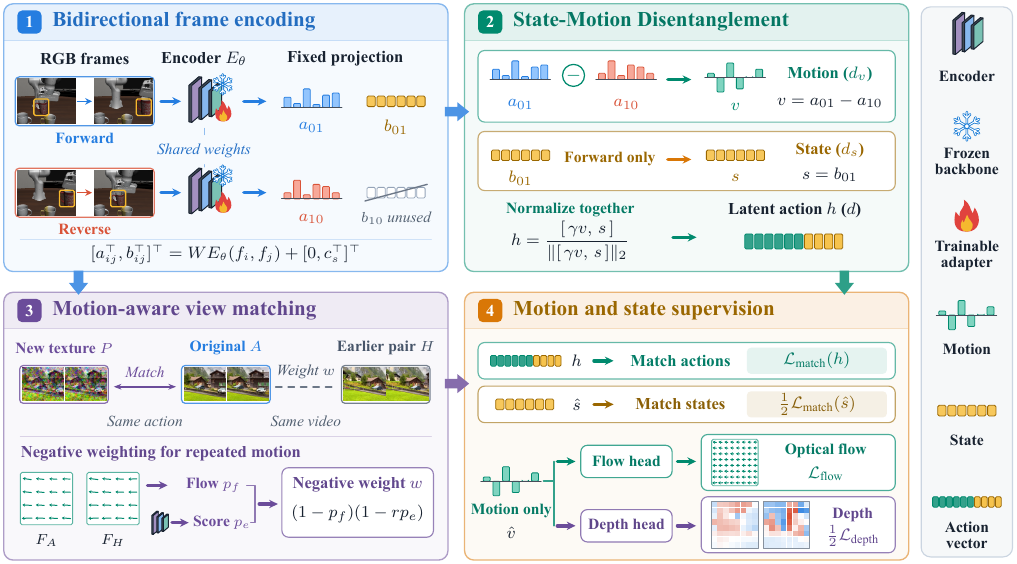}
    \caption{\textbf{State-Motion Disentanglement.}
    \emph{Top.} We encode the same pair in both orders, subtract the motion features and keep the forward state features. We normalize $[\gamma v,s]$ jointly to obtain $h$.
    \emph{Bottom.} We match views using $h$ and again using $\hat s$. Only $\hat v$ predicts flow and relative depth changes.}
    \label{fig:method}
\end{figure*}

\paragraph{Cross-scene action transfer and disentangled structure.}
View matching~\citep{tcn} and temporal alignment~\citep{tcc} help identify the same action across scenes, extended by MVP-LAM~\citep{mvplam}, Olaf-World~\citep{olaf}, ConLA~\citep{conla}, and CLAP~\citep{clap}. OnlyAct~\citep{onlyact2026} constructs a second view by replacing the background; while background motion can obscure hand movement~\citep{ego}, it reveals camera turns in navigation, so we instead preserve scene motion by warping a random texture with optical flow. Complementary work exploits temporal order---detecting shuffled frames~\citep{shuffle,odd}, backward playback~\citep{arrow}, or speed~\citep{speednet,pace}---and structures latent actions to compose or reverse consistently~\citep{additive,alam}, such as DOLA~\citep{dola}, which subtracts single-frame embeddings. Other methods separate spatial structure from appearance~\citep{dila}, agent states from transitions~\citep{state}, or transition extent from type~\citep{polar}. We subtract joint encodings of the \emph{same frame pair} in opposite orders to guarantee exact sign reversal~\citep{algebra}, while retaining forward features for persistent states such as a sustained grasp.

\paragraph{Supervision from optical flow and depth.}
Optical flow has long complemented appearance cues in action recognition~\citep{twostream}, and point trackers~\citep{tapir,cotracker} provide dense trajectories that guide robot policies~\citep{wen2024atm}. Depth cues further expose out-of-plane motion toward or away from the camera, exploited by LAWM-3D~\citep{law3d} via multi-view RGB-D reconstruction, UNILARN~\citep{unilarn} via shared and separate color-depth features, and GeoLAM~\citep{geo} via 3D displacement and surface-orientation prediction. Unlike approaches that require depth sensors or multi-view inputs at test time, we use estimated optical flow and relative depth strictly as auxiliary training supervision on the motion branch, keeping inference purely RGB.

\section{Method}

\subsection{Problem Formulation}
\label{sec:problem_formulation}
Let $\mathcal D=\{(f_0^{(i)},f_1^{(i)})\}_{i=1}^N$ be a set of ordered RGB frame pairs from unlabeled videos. We adapt a pretrained image or video encoder to infer a unit-norm latent action
\[
h=h_\theta(f_0,f_1)\in\mathbb R^{d},\qquad \|h\|_2=1.
\]
The goal is to represent the same action consistently across scenes. For a robot carrying a mug, $h$ should distinguish leftward from rightward motion while preserving the fact that the gripper stays closed (Figure~\ref{fig:method}). We estimate flow and depth from video during training, without action labels, camera calibration or depth sensors. At inference, $h_\theta$ uses only the two RGB frames.

\subsection{State-Motion Disentanglement}
\label{sec:motion_state}
We encode both frame orders with a shared backbone $E_\theta$. Image encoders add learned frame-position embeddings and apply joint attention across patches of both frames, whereas video encoders process the two-frame clip directly. We project the mean patch feature with a fixed random matrix $W$,
\begin{equation}
\begin{bmatrix} a_{ij} \\ b_{ij} \end{bmatrix}
= W E_\theta(f_i,f_j)+\begin{bmatrix}0\\ c_s\end{bmatrix}.
\label{eq:projection}
\end{equation}
We partition the projected representation into a motion branch $v\in\mathbb R^{d_v}$ and a state branch $s\in\mathbb R^{d_s}$ ($d_v+d_s=d$),
\begin{equation}
v=a_{01}-a_{10}, \qquad s=b_{01}.
\label{eq:raw}
\end{equation}
Swapping the frames negates $v$ by construction. We impose no such constraint on $s$, which can retain both grasp and motion cues. Normalizing $v$ alone would discard motion magnitude, so we scale $v$ by $\gamma>0$ and normalize both branches jointly,
\begin{equation}
h=\frac{[\,\gamma v,\,s\,]}{\sqrt{\gamma^2\|v\|_2^2+\|s\|_2^2}}\in\mathbb R^{d}.
\label{eq:split_joint}
\end{equation}
Smaller $\|v\|_2$ relative to $\|s\|_2$ gives motion less weight in $h$. Frame order determines how $v$ changes sign. We use flow and depth changes to teach it which movement occurred (Section~\ref{sec:motion_targets}). Appendix~\ref{app:hparams} gives dimensions and scales.

\subsection{Motion-Aware View Matching}
\label{sec:training_pairs}
For each pair $A$, we create a second view $P$ and sample a negative pair $H$ from a disjoint interval of the same video. For fixed cameras, we composite the foreground onto a new background with the same spatial shift in both frames.

A still background would erase camera motion during a pan. When replacement fails and flow $u$ is available, we blend a random texture $\epsilon_0$ into the first frame and move it with the flow in the second,
\begin{equation}
\begin{aligned}
\epsilon_1(x)&=\epsilon_0(x-u(x)),\\
P_t(x)&=\sqrt{1-\alpha_t(x)^2}\,f_t(x)
            +\tfrac12\alpha_t(x)\epsilon_t(x).
\end{aligned}
\label{eq:texture}
\end{equation}
We warp the blending strength $\alpha_t(x)$ at pixel $x$ with the same flow and use less texture on moving objects.

Pairs from one video are hard to distinguish, and during a long pan $H$ may even repeat the action in $A$. To downweight repeated actions, we compare pooled flow fields $F_A,F_H$,
\begin{equation}
q_f=1-\frac{\|F_A-F_H\|_2}{\|F_A\|_2+\|F_H\|_2+1}.
\label{eq:flow_similarity}
\end{equation}
We check whether $h(A)$ and $h(H)$ remain similar across changes in appearance. We use recent examples to map flow and feature similarities to scores $p_f,p_e\in[0,1]$ (Appendix~\ref{app:hparams}). Higher scores indicate a likely repeat, so we weight $H$ by
\begin{equation}
w=(1-p_f)(1-rp_e).
\label{eq:weight}
\end{equation}
We rely on flow early in training and linearly anneal $r$ from $0$ to $1$ during training (Appendix~\ref{app:hparams}).

Let $\mathcal B$ contain the $3B$ views in a batch of $B$ triplets. Each query $Q\in\{A_i,P_i\}$ should retrieve the other view $Q^+$ of the same action. For unit features $g$, define $k_g(Q,X)=\exp(g(Q)^\top g(X)/\tau)$ with temperature $\tau$. The weighted view-matching loss for a query is
\begin{equation}
\ell_g(Q)=-\log
\frac{k_g(Q,Q^+)}
{\sum_{X\in\mathcal B\setminus\{Q\}}\omega_i(X)\,k_g(Q,X)} ,
\label{eq:nce}
\end{equation}
where $\omega_i(H_i)=w_i$ and all other weights are one. Averaging over the $2B$ queries gives $\mathcal L_{\rm match}(g)$.

\begin{table*}[t]
\centering
\caption{\textbf{Linear action prediction.} We average over three probes per dataset and, for adapted models, three training seeds. Avg.\ excludes Procgen (macro-F1) and averages $R^2$ over 12 datasets. $^\circ$ marks datasets that share videos with the unlabeled pool. AdaWorld and DreamDojo use checkpoints retrained by \citet{onlyact2026}. Within each encoder, \textbf{bold} and \underline{underlining} indicate the top two scores. $\Delta$ is our score minus the stronger baseline in each column, before rounding.}
\label{tab:trifecta}
\definecolor{ActionGain}{HTML}{087345}
\definecolor{ActionLoss}{HTML}{B33537}
\newcommand{\gain}[1]{\textcolor{ActionGain}{+#1}}
\newcommand{\loss}[1]{\textcolor{ActionLoss}{$-$#1}}
\setlength{\tabcolsep}{2.3pt}
\renewcommand{\arraystretch}{1.16}
\fontsize{8}{9.4}\selectfont
\resizebox{\linewidth}{!}{%
\begin{tabular}{l*{14}{c}}
\toprule
 & \multicolumn{9}{c}{\textit{Robot manipulation} ($R^2$)} & \multicolumn{3}{c}{\textit{Camera navigation} ($R^2$)} & \multicolumn{1}{c}{\textit{Game (F1)}} & \\
\cmidrule(lr){2-10}\cmidrule(lr){11-13}\cmidrule(lr){14-14}
\textbf{Representation} & LIBERO$^\circ$ & DROID$^\circ$ & RLBench & RoboCasa & DROID-IPRL & MetaWorld & MUTEX & robosuite & RoboDesk & SpatialVID$^\circ$ & ARKitScenes & RE10K & Procgen & \textbf{Avg.} \\
\midrule
AdaWorld & 0.199 & 0.011 & 0.136 & $-$0.154 & 0.009 & $-$0.045 & 0.191 & 0.121 & 0.170 & 0.108 & 0.006 & 0.046 & 0.063 & 0.0665 \\
DreamDojo & 0.324 & 0.071 & 0.246 & 0.034 & 0.162 & 0.156 & 0.425 & 0.319 & 0.268 & 0.266 & 0.087 & 0.173 & 0.092 & 0.2109 \\
\midrule
DINOv2-L (frozen) & \textbf{0.668} & $-$0.326 & \textbf{0.585} & $-$0.249 & $-$0.020 & $-$0.194 & \underline{0.334} & \underline{0.313} & \underline{0.554} & $-$0.190 & \underline{0.330} & $-$0.343 & \underline{0.138} & 0.1219 \\
DINOv2-L + OnlyAct & 0.473 & \underline{$-$0.075} & 0.378 & \underline{0.036} & \underline{$-$0.005} & \underline{$-$0.076} & 0.279 & 0.288 & 0.316 & \underline{0.273} & $-$0.041 & \underline{$-$0.032} & 0.120 & \underline{0.1513} \\
\rowcolor{TableFocus}
\textbf{DINOv2-L + Ours} & \underline{0.654} & \textbf{0.140} & \underline{0.563} & \textbf{0.283} & \textbf{0.284} & \textbf{0.342} & \textbf{0.604} & \textbf{0.708} & \textbf{0.603} & \textbf{0.612} & \textbf{0.624} & \textbf{0.683} & \textbf{0.214} & \textbf{0.5085} \\
\multicolumn{1}{r}{$\Delta$} & \loss{0.013} & \gain{0.215} & \loss{0.022} & \gain{0.247} & \gain{0.289} & \gain{0.418} & \gain{0.270} & \gain{0.395} & \gain{0.049} & \gain{0.338} & \gain{0.295} & \gain{0.715} & \gain{0.076} & \gain{0.3572} \\
\midrule
V-JEPA~2 (frozen) & \textbf{0.718} & $-$0.138 & 0.557 & $-$0.378 & 0.187 & 0.150 & 0.528 & 0.450 & 0.520 & 0.304 & \underline{0.666} & 0.596 & 0.143 & 0.3468 \\
V-JEPA~2 + OnlyAct & 0.634 & \underline{0.189} & \underline{0.571} & \underline{0.315} & \underline{0.286} & \underline{0.334} & \underline{0.570} & \underline{0.695} & \underline{0.571} & \underline{0.544} & 0.579 & \underline{0.609} & \textbf{0.199} & \underline{0.4912} \\
\rowcolor{TableFocus}
\textbf{V-JEPA~2 + Ours} & \underline{0.642} & \textbf{0.194} & \textbf{0.574} & \textbf{0.328} & \textbf{0.305} & \textbf{0.365} & \textbf{0.588} & \textbf{0.726} & \textbf{0.592} & \textbf{0.686} & \textbf{0.753} & \textbf{0.748} & \underline{0.185} & \textbf{0.5418} \\
\multicolumn{1}{r}{$\Delta$} & \loss{0.076} & \gain{0.004} & \gain{0.003} & \gain{0.014} & \gain{0.019} & \gain{0.030} & \gain{0.019} & \gain{0.031} & \gain{0.021} & \gain{0.143} & \gain{0.086} & \gain{0.140} & \loss{0.014} & \gain{0.0505} \\
\bottomrule
\end{tabular}}
\end{table*}

\subsection{Motion and State Supervision}
\label{sec:motion_targets}
\label{sec:objective}
Let $\hat v$ and $\hat s$ denote unit-normalized $v$ and $s$. The full action $h$ can match two views using motion alone. For \emph{state matching}, we repeat Eq.~\eqref{eq:nce} using only $\hat s$. The state branch must identify the same transition against a different background without access to $v$ or gripper labels.

We estimate optical flow from the frame pair and summarize the flow field into spatial cell averages, a direction histogram, and mean displacements (Appendix~\ref{app:hparams}).

A mug can move toward the camera while its center barely shifts in the image. To capture this out-of-plane motion, we estimate monocular relative depth for both frames and measure the change in log disparity $z_t$ along a moving point and at a fixed pixel,
\begin{equation}
\begin{aligned}
\Delta_{\rm track}(x)&=z_1(x+u(x))-z_0(x),\\
\Delta_{\rm fixed}(x)&=z_1(x)-z_0(x).
\end{aligned}
\label{eq:depth}
\end{equation}
The first follows a point on the mug. The second measures the change at the original pixel. Spatially pooling both maps forms the relative depth target (Appendix~\ref{app:hparams}).

For $k\in\{\mathrm{flow},\mathrm{depth}\}$, a linear head $D_k$ predicts the standardized target $y_k$ of dimension $d_k$ from motion alone. For a view $X$, the error is
\begin{equation}
e_k(X)=\frac{\|D_k(\hat v(X))-y_k(X)\|_2^2}{d_k}.
\label{eq:reg}
\end{equation}
We average $e_k$ across views to obtain $\mathcal L_{\rm flow}$ and $\mathcal L_{\rm depth}$ (Appendix~\ref{app:hparams}). Our training objective is
\begin{equation}
\begin{aligned}
\mathcal L={}&\mathcal L_{\rm match}(h)+\tfrac12\mathcal L_{\rm match}(\hat s)\\
             &+\mathcal L_{\rm flow}+\tfrac12\mathcal L_{\rm depth}.
\end{aligned}
\label{eq:objective}
\end{equation}
We train low-rank adapters, the two heads, and frame-position embeddings for image backbones, discarding both prediction heads after training.

\section{Experiments}
\subsection{Experimental Setup}

\paragraph{Benchmarks and metrics.}
Following OnlyAct~\citep{onlyact2026}, we freeze each encoder and fit a linear probe on each dataset to predict the recorded action from two frames. We average test $R^2$ over nine manipulation datasets (LIBERO, DROID, RLBench, RoboCasa, DROID-IPRL, MetaWorld, MUTEX, robosuite, and RoboDesk) and three navigation datasets (SpatialVID, ARKitScenes, and RealEstate10K, denoted RE10K), and report macro-F1 separately across the 15 discrete actions in Procgen~\citep{procgen}.

\paragraph{Baselines.}
We compare our method with two baselines on DINOv2-L (image) and V-JEPA~2-L (video; denoted V-JEPA~2 below): \emph{Frozen}, which uses pretrained features directly, and \emph{OnlyAct}, which learns a single action vector by matching views across backgrounds. We also include the AdaWorld~\citep{adaworld2025} and DreamDojo~\citep{dreamdojo} latent-action encoders retrained by the OnlyAct authors (Tables~\ref{tab:trifecta} and~\ref{tab:perds_cross}).

\paragraph{Implementation details.}
We train OnlyAct and our method on the same unlabeled videos for 10,000 updates using rank-16 LoRA and AdamW with identical learning rate and batch size. Main comparisons average over three probes per dataset on fixed splits and three training seeds per adapted model (Appendices~\ref{app:hparams} and~\ref{app:perds}).

\subsection{Main Results}
We measure the gap in mean $R^2$ between DINOv2-L and V-JEPA~2, first with OnlyAct and then with our method (Table~\ref{tab:trifecta}).
\observation{Our method closes 90.2\% of the gap between the image and video encoders.}
In every run, our DINOv2-L model surpasses V-JEPA~2 trained with OnlyAct (0.5085 vs.\ 0.4912), while V-JEPA~2 retains only a small lead (0.0332) when both encoders use our method. We observe a similar reduction after removing videos shared with the probe splits and retraining (Table~\ref{tab:filtered}).

\begin{table*}[t]
\centering
\caption{\textbf{Component ablations for action prediction.} We train each variant at seed~0 and average $R^2$ over three probes per dataset. Both single-branch variants in (b) retain moving texture and negative reweighting. Gap is V-JEPA~2 minus DINOv2-L over 12 datasets before rounding. $^\dagger$ marks resumed runs (Appendix~\ref{app:checks}).}
\label{tab:ablation}
\small
\setlength{\tabcolsep}{2.6pt}
\renewcommand{\arraystretch}{1.04}
\begin{tabularx}{\textwidth}{L*{7}{C{34pt}}}
\toprule
 & \multicolumn{3}{c}{\textit{DINOv2-L} ($R^2$)} & \multicolumn{3}{c}{\textit{V-JEPA 2} ($R^2$)} & \\
\cmidrule(lr){2-4}\cmidrule(lr){5-7}
\textbf{(a) Cumulative additions} & \textbf{All} & \textbf{Manip.} & \textbf{Nav.} & \textbf{All} & \textbf{Manip.} & \textbf{Nav.} & \textbf{Gap} \\
\midrule
OnlyAct & 0.1703 & 0.1988 & 0.0847 & 0.4920 & 0.4606 & 0.5860 & 0.3217 \\
$+$ Motion and state branches ($v=a_{01}-a_{10}$, $s=b_{01}$) & 0.1749 & 0.2020 & 0.0935 & 0.4879 & 0.4645 & 0.5580 & 0.3129 \\
$+$ State matching & 0.2834 & 0.3250 & 0.1587 & 0.4840\rlap{$^\dagger$} & 0.4592 & 0.5585 & 0.2006 \\
$+$ Motion supervision (flow and depth change) & 0.4170\rlap{$^\dagger$} & 0.3791 & 0.5305 & 0.5357 & 0.4785 & 0.7072 & 0.1187 \\
$+$ Moving texture (no negative reweighting) & 0.4919 & 0.4474 & 0.6252 & 0.5381 & 0.4788 & 0.7157 & 0.0462 \\
\rowcolor{TableFocus}
\textbf{$+$ Negative reweighting (Ours, full)} & \textbf{0.5148} & \textbf{0.4708} & \textbf{0.6469} & \textbf{0.5490} & \textbf{0.4867} & \textbf{0.7361} & 0.0342 \\
\midrule
\textbf{(b) Changes to the full model} & \textbf{All} & \textbf{Manip.} & \textbf{Nav.} & \textbf{All} & \textbf{Manip.} & \textbf{Nav.} & \textbf{Gap} \\
\midrule
w/o branch separation or motion supervision (one branch) & 0.2413 & 0.2886 & 0.0993 & 0.5161 & 0.4703 & 0.6535 & 0.2748 \\
w/o branch separation (one branch, predict from $h$) & 0.4869\rlap{$^\dagger$} & 0.4457 & 0.6105 & 0.5223 & 0.4584 & 0.7140 & 0.0354 \\
w/o restricting flow and depth heads to $\hat v$ (use $h$) & 0.5081 & 0.4631 & 0.6432 & 0.5405 & 0.4783 & 0.7269 & 0.0323 \\
w/o antisymmetric differencing ($v=a_{01}$) & 0.4838 & 0.4433 & 0.6052 & 0.5124 & 0.4455 & 0.7132 & 0.0286 \\
w/o state matching & 0.4824 & 0.4327 & 0.6315 & 0.5417 & 0.4770 & 0.7360 & 0.0594 \\
w/o motion supervision & 0.4169 & 0.4256 & 0.3907 & 0.5151 & 0.4712 & 0.6469 & 0.0983 \\
w/o moving texture & 0.4449 & 0.4001 & 0.5790 & 0.5463 & 0.4855 & 0.7285 & 0.1014 \\
\rowcolor{TableFocus}
\textbf{Ours (full)} & \textbf{0.5148} & \textbf{0.4708} & \textbf{0.6469} & \textbf{0.5490} & \textbf{0.4867} & \textbf{0.7361} & 0.0342 \\
\bottomrule
\end{tabularx}
\end{table*}

We next compare our method with both baselines on each dataset (Tables~\ref{tab:trifecta} and~\ref{tab:action_summary}).
\observation{Both encoders improve over OnlyAct on every continuous action dataset.}
Both encoders gain more on camera navigation than on robot manipulation. Navigation accounts for 75\% of the gain for V-JEPA~2. Frozen features still lead on LIBERO for both encoders and on RLBench for DINOv2-L, while only DINOv2-L improves on discrete Procgen actions.

\subsection{Data and Model Scaling}
\label{sec:scaling}
\begin{figure}[!ht]
    \centering
    \includegraphics[width=\columnwidth]{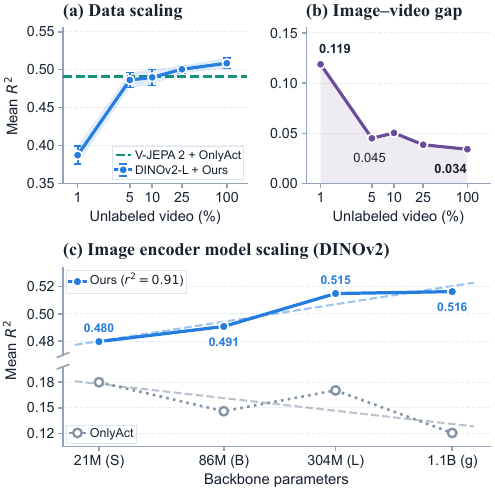}
    \caption{\textbf{Data and model scaling.} \textbf{(a)} Mean $R^2$ and one standard deviation across three DINOv2-L runs; the dashed line marks V-JEPA~2 with OnlyAct on the full pool. \textbf{(b)} Image--video $R^2$ gap in a matched run across data fractions. \textbf{(c)} DINOv2 backbone scaling from 21M to 1.1B parameters with log-linear fits.}
    \label{fig:scaling}
\end{figure}

We vary the amount of unlabeled video from 1\% to 100\% of the training pool at a fixed number of updates. We then train four sizes of DINOv2 on the full pool (Figure~\ref{fig:scaling}).

\observation{DINOv2-L benefits more from additional video than V-JEPA~2.}
The image encoder makes its largest gain between 1\% and 5\% of the training pool. At 5\%, its three-run mean already approaches that of V-JEPA~2 trained with OnlyAct on all videos. Estimating normalization statistics from the subset alone gives a similar result (Table~\ref{tab:seeds}). In the matched run, the gap between our two encoders falls from 0.119 at 1\% to 0.034 on the full pool, with a small increase at 10\%.

\begin{table*}[t]
\centering
\caption{\textbf{Branch swaps on held-out tasks.} We score arm direction against the motion source for different or matching gripper labels. We average over three seeds and, for Random, 32 splits matched in dimension and norm.}
\label{tab:parts}
\small
\setlength{\tabcolsep}{1.6pt}
\renewcommand{\arraystretch}{1.04}
\begin{tabular*}{\textwidth}{@{\extracolsep{\fill}}ll*{3}{c}*{3}{c}*{2}{c}*{2}{c}@{}}
\toprule
 & & \multicolumn{6}{c}{\textbf{Linear prediction} ($R^2$)} & \multicolumn{4}{c}{\textbf{Arm direction accuracy} (\%)} \\
\cmidrule(lr){3-8}\cmidrule(lr){9-12}
 & & \multicolumn{3}{c}{\textit{Arm translation}} & \multicolumn{3}{c}{\textit{Gripper label}} & \multicolumn{2}{c}{\textit{Labels differ}} & \multicolumn{2}{c}{\textit{Labels match}} \\
\cmidrule(lr){3-5}\cmidrule(lr){6-8}\cmidrule(lr){9-10}\cmidrule(lr){11-12}
\textbf{Dataset} & \textbf{Encoder} & Motion & State & Full & Motion & State & Full & Random & Swap & Random & Swap \\
\midrule
LIBERO & DINOv2-L & 0.606 & 0.600 & \textbf{0.674} & 0.223 & \textbf{0.424} & 0.421 & 81.6 & \textbf{87.5} & 77.5 & \textbf{80.8} \\
 & V-JEPA~2 & 0.726 & 0.700 & \textbf{0.756} & 0.273 & 0.369 & \textbf{0.402} & 74.1 & \textbf{95.0} & 70.1 & \textbf{87.8} \\
\midrule
RLBench & DINOv2-L & \textbf{0.617} & 0.514 & 0.601 & 0.227 & \textbf{0.323} & 0.303 & 72.3 & \textbf{85.2} & 74.7 & \textbf{87.5} \\
 & V-JEPA~2 & \textbf{0.693} & 0.639 & 0.691 & 0.218 & \textbf{0.351} & 0.310 & 67.6 & \textbf{80.7} & 69.8 & \textbf{83.9} \\
\bottomrule
\end{tabular*}
\end{table*}

We next compare the two methods at each model size (Table~\ref{tab:backbones}).
\observation{Larger image encoders improve action prediction with our method.}
With OnlyAct, DINOv2-g scores lower than DINOv2-S. With our method, mean $R^2$ rises from 0.480 to 0.516 across the same range. The four scores rise approximately linearly with log parameter count ($r^2=0.91$), with little improvement from L to g. We see a similar plateau for V-JEPA~2-L and V-JEPA~2-g. On Qwen3-VL-8B~\citep{li2026qwenembedding}, our method improves over OnlyAct on all 12 datasets (Table~\ref{tab:perds_cross}).

\subsection{Ablation Study}
We add components to OnlyAct one at a time and train each variant at seed~0 (Table~\ref{tab:ablation}a).
\observation{Splitting the action alone changes little.}
State matching improves DINOv2-L mainly on manipulation. Adding flow and depth prediction gives both encoders their largest gain on navigation. V-JEPA~2 first exceeds OnlyAct at this step. Moving the texture with the flow and downweighting repeated actions further narrow the gap.

We next vary the training of a single branch (Table~\ref{tab:ablation}b).
\observation{One branch captures most of the DINOv2-L gain.}
Moving texture and negative reweighting raise mean $R^2$ from 0.1703 to 0.2413. With flow and depth prediction, it reaches 0.4869. With the same prediction targets on $h$, adding separate branches and state matching improves both encoders. Predicting from $\hat v$ alone works best.

To isolate frame order, we keep both branches and all losses fixed.
\observation{Subtracting reversed features helps both encoders.}
Replacing $a_{01}$ with $a_{01}-a_{10}$ adds 0.031 to mean $R^2$ on DINOv2-L and 0.037 on V-JEPA~2. The gain holds across all three DINOv2-L seeds (Table~\ref{tab:seeds}). In separate tests, removing motion supervision mainly hurts navigation, while removing state matching mainly hurts manipulation.

\begin{table*}[t]
\centering
\caption{\textbf{Transferring arm and camera motion.} We average cosine across datasets. $N$ counts pairs for cosine and conflicting steps for accuracy. Still predictions count as errors. Gaps use unrounded scores (V-JEPA~2 minus DINOv2-L).}
\label{tab:encoder_transfer}
\small
\setlength{\tabcolsep}{2.6pt}
\renewcommand{\arraystretch}{1.1}
\begin{tabularx}{\textwidth}{LC{54pt}C{22pt}*{2}{C{50pt}C{50pt}C{36pt}}}
\toprule
 & & & \multicolumn{3}{c}{\textit{OnlyAct}} & \multicolumn{3}{c}{\textit{Ours}} \\
\cmidrule(lr){4-6}\cmidrule(lr){7-9}
\textbf{Evaluation} & \textbf{Subset} & $N$ & \textbf{DINOv2-L} & \textbf{V-JEPA 2} & \textbf{Gap} & \textbf{DINOv2-L} & \textbf{V-JEPA 2} & \textbf{Gap} \\
\midrule
Shared pairs & LIBERO & 40 & 0.371 & 0.921 & 0.551 & 0.904 & 0.924 & 0.019 \\
 & RLBench & 39 & $-$0.049 & 0.673 & 0.722 & 0.660 & 0.698 & 0.037 \\
 & SpatialVID & 20 & $-$0.221 & 0.608 & 0.829 & 0.708 & 0.750 & 0.042 \\
\rowcolor{TableFocus}
 & \textbf{Mean} & 99 & 0.034 & 0.734 & \textbf{0.700} & 0.758 & 0.791 & \textbf{0.033} \\
\midrule
Shared steps & LIBERO & 40 & 0.371 & 0.924 & 0.553 & 0.911 & 0.927 & 0.016 \\
 & RLBench & 37 & $-$0.045 & 0.717 & 0.762 & 0.664 & 0.725 & 0.061 \\
 & SpatialVID & 19 & $-$0.170 & 0.600 & 0.770 & 0.704 & 0.738 & 0.034 \\
\rowcolor{TableFocus}
 & \textbf{Mean} & 96 & 0.052 & 0.747 & \textbf{0.695} & 0.760 & 0.797 & \textbf{0.037} \\
\midrule
Follows source (\%) & Step 1 & 34 & 11.8 & 73.5 & \textbf{61.8} & 79.4 & 79.4 & \textbf{0.0} \\
 & Steps 1--6 & 202 & 26.7 & 74.8 & \textbf{48.0} & 78.2 & 82.7 & \textbf{4.5} \\
\rowcolor{TableFocus}
 & \textbf{Steps 1--19} & 879 & 36.7 & 82.4 & \textbf{45.6} & 83.0 & 87.5 & \textbf{4.4} \\
\bottomrule
\end{tabularx}
\end{table*}

\begin{figure*}[t]
    \centering
    \includegraphics[width=\textwidth]{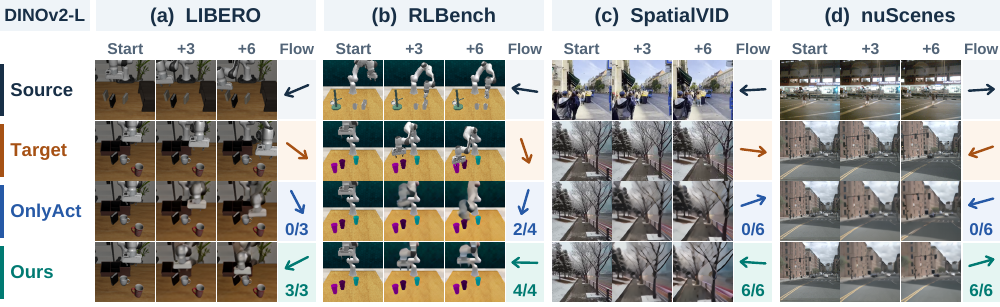}
    \caption{\textbf{Motion transfer with DINOv2-L.} Both methods see the same six target frames ending at \emph{Start}. Arrows show mean flow when the recordings move in opposing directions within the first six steps. Fractions count predictions that follow the source on these steps. Figure~\ref{fig:full_rollouts} shows full 19-step sequences.}
    \label{fig:paired_dino}
\end{figure*}

\begin{table*}[t]
\centering
\caption{\textbf{Zero-shot command controllability with a frozen generator (step 0).} Following OnlyAct~\citep{onlyact2026}, we report \emph{Follow} (command accuracy on discrete domains; Spearman correlation on nuScenes) and \emph{Control} (PSNR gain in dB of the requested command over alternatives). \textbf{Avg.} averages the three discrete domains. Within each encoder, \textbf{bold} marks the higher score and $\Delta$ gives Ours minus OnlyAct. Fine-tuning curves at 200 and 800 updates appear in Appendix~\ref{app:updates}.}
\label{tab:follow}
\definecolor{ActionGain}{HTML}{087345}
\definecolor{ActionLoss}{HTML}{B33537}
\newcommand{\gain}[1]{\textcolor{ActionGain}{+#1}}
\newcommand{\loss}[1]{\textcolor{ActionLoss}{$-$#1}}
\small
\setlength{\tabcolsep}{3.2pt}
\renewcommand{\arraystretch}{1.15}
\resizebox{\linewidth}{!}{%
\begin{tabular}{l*{10}{c}}
\toprule
 & \multicolumn{2}{c}{\textit{DMLab}} & \multicolumn{2}{c}{\textit{Habitat}} & \multicolumn{2}{c}{\textit{Minecraft}} & \multicolumn{2}{c}{\textit{nuScenes}} & \multicolumn{2}{c}{\textbf{Avg. (discrete)}} \\
\cmidrule(lr){2-3}\cmidrule(lr){4-5}\cmidrule(lr){6-7}\cmidrule(lr){8-9}\cmidrule(lr){10-11}
\textbf{Representation} & Follow $\uparrow$ & Control $\uparrow$ & Follow $\uparrow$ & Control $\uparrow$ & Follow $\uparrow$ & Control $\uparrow$ & Follow $\uparrow$ & Control $\uparrow$ & \textbf{Follow $\uparrow$} & \textbf{Control $\uparrow$} \\
\midrule
DINOv2-L + OnlyAct & 0.344 & 0.07 & 0.350 & 0.15 & 0.416 & 1.22 & 0.595 & 0.02 & 0.370 & 0.48 \\
\rowcolor{TableFocus}
\textbf{DINOv2-L + Ours} & \textbf{0.818} & \textbf{4.45} & \textbf{0.598} & \textbf{2.91} & \textbf{0.788} & \textbf{6.58} & \textbf{0.938} & \textbf{0.21} & \textbf{0.734} & \textbf{4.65} \\
\multicolumn{1}{r}{$\Delta$} & \gain{0.474} & \gain{4.38} & \gain{0.248} & \gain{2.76} & \gain{0.372} & \gain{5.36} & \gain{0.343} & \gain{0.19} & \gain{0.364} & \gain{4.17} \\
\midrule
V-JEPA~2 + OnlyAct & 0.591 & 2.62 & \textbf{0.670} & \textbf{3.49} & 0.784 & 5.07 & 0.750 & 0.08 & 0.682 & 3.73 \\
\rowcolor{TableFocus}
\textbf{V-JEPA~2 + Ours} & \textbf{0.850} & \textbf{5.03} & 0.669 & 3.44 & \textbf{0.807} & \textbf{6.52} & \textbf{0.952} & \textbf{0.34} & \textbf{0.775} & \textbf{5.00} \\
\multicolumn{1}{r}{$\Delta$} & \gain{0.259} & \gain{2.41} & \loss{0.001} & \loss{0.05} & \gain{0.023} & \gain{1.45} & \gain{0.202} & \gain{0.26} & \gain{0.093} & \gain{1.27} \\
\bottomrule
\end{tabular}}
\end{table*}

\begin{figure}[!t]
    \centering
    \includegraphics[width=\columnwidth]{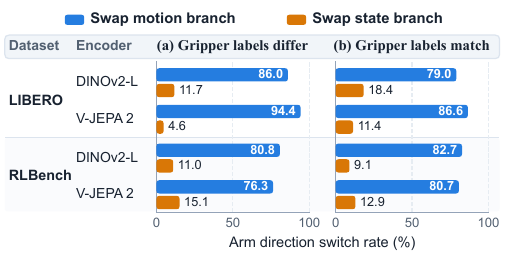}
    \caption{\textbf{Arm direction after a branch swap.} Switch rates when swapping motion or state alone for pairs with \textbf{(a)} different and \textbf{(b)} matching gripper labels, averaged over three seeds (accuracy in Table~\ref{tab:parts}).}
    \label{fig:swap_changes}
\end{figure}

\begin{figure}[!t]
    \centering
    \includegraphics[width=\columnwidth]{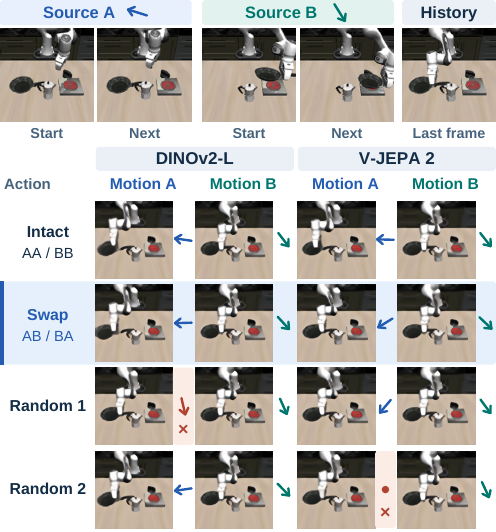}
    \caption{\textbf{Swapping state in LIBERO.} $AB$ uses motion from $A$ and state from $B$, and $BA$ reverses the roles. Arrows show first-frame flow. Crosses mark wrong directions or too little motion (dot).}
    \label{fig:swap_pan}
\end{figure}

We probe each branch on held-out tasks (Table~\ref{tab:parts}).
\observation{State predicts the gripper label better than motion.}
Both branches predict arm translation. The advantage for gripper labels holds at equal width on LIBERO and RLBench (Table~\ref{tab:branch_checks}).

We swap branches between opposing arm movements in the same task, keeping the predictor fixed (Figure~\ref{fig:swap_changes}).
\observation{Arm direction follows motion even when gripper labels match.}
For matching labels, direction switches in 79--87\% of motion swaps and 9--18\% of state swaps. With either matching or different labels, accuracy exceeds the mean of 32 random splits matched in size and norm (Table~\ref{tab:parts}, Appendix~\ref{app:swap}).

\begin{figure}[!tb]
    \centering
    \includegraphics[width=\columnwidth]{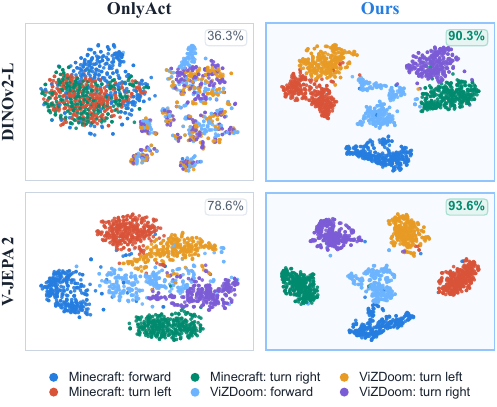}
    \caption{\textbf{Action clusters across games.} Each t-SNE plot shows the same 1,800 frame pairs, following \citet{onlyact2026}. Cross-game retrieval accuracy rises from 36.3\% to 90.3\% for DINOv2-L and from 78.6\% to 93.6\% for V-JEPA~2.}
    \label{fig:clusters}
\end{figure}

\subsection{Zero-Shot Controllability in Video Generation}
\label{sec:controllability}
We repeat the swap in AdaWorld on 33 LIBERO and RLBench tasks with opposing motions, fixing the noise and six input frames from a third demonstration.
\observation{The first generated movement usually follows the motion source.}
In Figure~\ref{fig:swap_pan}, the arm moves left under $AB$ and down to the right under $BA$. For motion $A$, a random split can reverse the movement or leave the arm nearly still. Across tasks, each model follows the motion source in 61 of 66 swaps and 64 of 66 intact actions. Swapping branches improves accuracy over random splits matched in size and norm by 7.6 percentage points for DINOv2-L and 8.3 for V-JEPA~2 (Table~\ref{tab:swap_video}, Figure~\ref{fig:swap_frames}).

\paragraph{Cross-scene motion transfer.}
We generate 19 frames using actions from another scene (Figure~\ref{fig:paired_dino}). We use the published generator for V-JEPA~2 with OnlyAct~\citep{onlyact2026} and train the other AdaWorld adapters on the same clips with frozen encoders. When motions conflict, the prediction must move and its flow must point closer to the source (Appendix~\ref{app:flow}).
\observation{Both encoders follow the source more often than with OnlyAct.}
Across 879 conflicting steps on LIBERO, RLBench and SpatialVID, accuracy rises from 36.7\% to 83.0\% for DINOv2-L and from 82.4\% to 87.5\% for V-JEPA~2 (Table~\ref{tab:encoder_transfer}). The gap between encoders in mean flow cosine falls from 0.700 to 0.033. We report driving separately and evaluate frame reversal in Appendix~\ref{app:paired} (Table~\ref{tab:transfer_pairs}).

\paragraph{Following commands.}
We freeze the generator and average 100 latent actions per command in DMLab~\citep{dmlab}, Habitat~\citep{habitat} and Minecraft~\citep{vpt}. For nuScenes~\citep{nuscenes}, a two-layer network maps displacement to an action (Table~\ref{tab:follow}).
\observation{Both encoders improve on average before fine-tuning.}
Without generator fine-tuning, DINOv2-L nearly doubles discrete Follow ($0.370 \to 0.734$) and boosts Control nearly $10\times$ ($0.48 \to 4.65$~dB), while reaching $0.938$ correlation on nuScenes. V-JEPA~2 also improves ($0.682 \to 0.775$ Follow, $3.73 \to 5.00$~dB Control, $0.952$ on nuScenes), mainly by eliminating turn-vs-forward confusions on DMLab (Tables~\ref{tab:commands} and~\ref{tab:turns}). Both encoders retrieve matching actions more often across Minecraft~\citep{teco} and ViZDoom~\citep{vizdoom} (Figure~\ref{fig:clusters}).

\paragraph{Command fine-tuning.}
We tune only the mapping for 800 updates with the generator frozen (Table~\ref{tab:frozen}), and compare with joint updates (Tables~\ref{tab:t3} and~\ref{tab:adapt}).
\observation{Mapping-only tuning closes most of the gap on V-JEPA~2, while DINOv2-L keeps a clear lead.}
DINOv2-L+Ours stays well ahead of OnlyAct ($0.745$ vs.\ $0.486$ discrete Follow; $0.808$ vs.\ $0.713$ on nuScenes), whereas V-JEPA~2+OnlyAct recovers most DMLab turns once its mapping is tuned ($0.769$ for Ours vs.\ $0.763$ for OnlyAct). After joint updates, discrete scores converge and our V-JEPA~2 leads on nuScenes ($0.955$).

\section{Conclusion}
Motion supervision and view matching that preserves motion account for most of the DINOv2-L gain over OnlyAct in our single-branch experiment. Separating state from motion and supervising each branch improves both encoders further. Both branches encode arm movement, yet the predicted direction usually follows the motion source after a swap. The full method closes 90.2\% of the image--video $R^2$ gap and improves motion transfer and zero-shot command following. Video pretraining helps most when adaptation data are scarce.

\bibliography{ref}

@inproceedings{bco,
  title={{Behavioral Cloning from Observation}},
  author={Torabi, Faraz and Warnell, Garrett and Stone, Peter},
  booktitle={IJCAI},
  year={2018},
  eprint={1805.01954},
  archivePrefix={arXiv}
}

@inproceedings{vpt,
  title={{Video PreTraining (VPT): Learning to Act by Watching Unlabeled Online Videos}},
  author={Baker, Bowen and Akkaya, Ilge and Zhokhov, Peter and Huizinga, Joost and Tang, Jie and Ecoffet, Adrien and Houghton, Brandon and Sampedro, Raul and Clune, Jeff},
  booktitle={NeurIPS},
  year={2022},
  eprint={2206.11795},
  archivePrefix={arXiv}
}

@inproceedings{ilpo,
  title={{Imitating Latent Policies from Observation}},
  author={Edwards, Ashley D. and Sahni, Himanshu and Schroecker, Yannick and Isbell, Charles L.},
  booktitle={ICML},
  year={2019},
  eprint={1805.07914},
  archivePrefix={arXiv}
}

@inproceedings{schmidt2024lapo,
  title={{Learning to Act without Actions}},
  author={Schmidt, Dominik and Jiang, Minqi},
  booktitle={ICLR},
  year={2024},
  eprint={2312.10812},
  archivePrefix={arXiv}
}

@inproceedings{adaworld2025,
  title={{AdaWorld: Learning Adaptable World Models with Latent Actions}},
  author={Gao, Shenyuan and Zhou, Siyuan and Du, Yilun and Zhang, Jun and Gan, Chuang},
  booktitle={ICML},
  year={2025},
  eprint={2503.18938},
  archivePrefix={arXiv}
}

@article{dreamdojo,
  title={{DreamDojo: A Generalist Robot World Model from Large-Scale Human Videos}},
  author={Gao, Shenyuan and Liang, William and Zheng, Kaiyuan and Malik, Ayaan and Ye, Seonghyeon and Yu, Sihyun and Tseng, Wei-Cheng and Dong, Yuzhu and Mo, Kaichun and Lin, Chen-Hsuan and others},
  journal={arXiv preprint arXiv:2602.06949},
  year={2026},
  eprint={2602.06949},
  archivePrefix={arXiv}
}

@inproceedings{ye2025lapa,
  title={{Latent Action Pretraining from Videos}},
  author={Ye, Seonghyeon and Jang, Joel and Jeon, Byeongguk and Joo, Sejune and Yang, Jianwei and Peng, Baolin and Mandlekar, Ajay and Tan, Reuben and Chao, Yu-Wei and Lin, Bill Yuchen and others},
  booktitle={ICLR},
  year={2025},
  eprint={2410.11758},
  archivePrefix={arXiv}
}

@inproceedings{bu2025univla,
  title={{UniVLA: Learning to Act Anywhere with Task-centric Latent Actions}},
  author={Bu, Qingwen and Yang, Yanting and Cai, Jisong and Gao, Shenyuan and Ren, Guanghui and Yao, Maoqing and Luo, Ping and Li, Hongyang},
  booktitle={RSS},
  year={2025},
  eprint={2505.06111},
  archivePrefix={arXiv}
}

@inproceedings{bruce2024genie,
  title={{Genie: Generative Interactive Environments}},
  author={Bruce, Jake and Dennis, Michael and Edwards, Ashley and Parker-Holder, Jack and Shi, Yuge and Hughes, Edward and Lai, Matthew and Mavalankar, Aditi and Steigerwald, Richie and Apps, Chris and others},
  booktitle={ICML},
  year={2024},
  eprint={2402.15391},
  archivePrefix={arXiv}
}

@article{failure,
  title={{Why Latent Actions Fail, and How to Prevent It}},
  author={Lee, Jung Min and Cho, Taehyun and Zhao, Li and Lee, Jungwoo},
  journal={arXiv preprint arXiv:2605.20223},
  year={2026},
  eprint={2605.20223},
  archivePrefix={arXiv}
}

@article{onlyact2026,
  title={{OnlyAct: Extracting Action Representations from Foundation Models for World Models}},
  author={Li, Runjia and Chen, Minghao and Xie, Junyu and Torr, Philip and Vedaldi, Andrea and Jakab, Tomas},
  journal={arXiv preprint arXiv:2611.14420},
  year={2026},
  eprint={2611.14420},
  archivePrefix={arXiv}
}

@article{mvp,
  title={{Masked Visual Pre-training for Motor Control}},
  author={Xiao, Tete and Radosavovic, Ilija and Darrell, Trevor and Malik, Jitendra},
  journal={arXiv preprint arXiv:2203.06173},
  year={2022},
  eprint={2203.06173},
  archivePrefix={arXiv}
}

@inproceedings{vc1,
  title={{Where Are We in the Search for an Artificial Visual Cortex for Embodied Intelligence?}},
  author={Majumdar, Arjun and Yadav, Karmesh and Arnaud, Sergio and Ma, Yecheng Jason and Chen, Claire and Silwal, Sneha and Jain, Aryan and Berges, Vincent-Pierre and Abbeel, Pieter and Malik, Jitendra and others},
  booktitle={NeurIPS},
  year={2023},
  eprint={2303.18240},
  archivePrefix={arXiv}
}

@inproceedings{zhou2024dinowm,
  title={{DINO-WM: World Models on Pre-trained Visual Features Enable Zero-Shot Planning}},
  author={Zhou, Gaoyue and Pan, Hengkai and LeCun, Yann and Pinto, Lerrel},
  booktitle={ICML},
  year={2025},
  eprint={2411.04983},
  archivePrefix={arXiv}
}

@article{oquab2024dinov2,
  title={{DINOv2: Learning Robust Visual Features without Supervision}},
  author={Oquab, Maxime and Darcet, Timoth{\'e}e and Moutakanni, Th{\'e}o and Vo, Huy and Szafraniec, Marc and Khalidov, Vasil and Fernandez, Pierre and Haziza, Daniel and Massa, Francisco and El-Nouby, Alaaeldin and others},
  journal={Transactions on Machine Learning Research},
  year={2024},
  eprint={2304.07193},
  archivePrefix={arXiv}
}

@article{assran2025vjepa2,
  title={{V-JEPA 2: Self-Supervised Video Models Enable Understanding, Prediction and Planning}},
  author={Assran, Mido and Bardes, Adrien and Fan, David and Garrido, Quentin and Howes, Russell and Komeili, Mojtaba and Muckley, Matthew and Rizvi, Ammar and Roberts, Claire and Sinha, Koustuv and others},
  journal={arXiv preprint arXiv:2506.09985},
  year={2025},
  eprint={2506.09985},
  archivePrefix={arXiv}
}

@article{worldmodels,
  title={{World Models}},
  author={Ha, David and Schmidhuber, J{\"u}rgen},
  journal={arXiv preprint arXiv:1803.10122},
  year={2018},
  eprint={1803.10122},
  archivePrefix={arXiv}
}

@inproceedings{planet,
  title={{Learning Latent Dynamics for Planning from Pixels}},
  author={Hafner, Danijar and Lillicrap, Timothy and Fischer, Ian and Villegas, Ruben and Ha, David and Lee, Honglak and Davidson, James},
  booktitle={ICML},
  year={2019},
  eprint={1811.04551},
  archivePrefix={arXiv}
}

@inproceedings{dreamer,
  title={{Dream to Control: Learning Behaviors by Latent Imagination}},
  author={Hafner, Danijar and Lillicrap, Timothy and Ba, Jimmy and Norouzi, Mohammad},
  booktitle={ICLR},
  year={2020},
  eprint={1912.01603},
  archivePrefix={arXiv}
}

@inproceedings{yang2024unisim,
  title={{Learning Interactive Real-World Simulators}},
  author={Yang, Sherry and Du, Yilun and Ghasemipour, Kamyar and Tompson, Jonathan and Kaelbling, Leslie Pack and Schuurmans, Dale and Abbeel, Pieter},
  booktitle={ICLR},
  year={2024},
  eprint={2310.06114},
  archivePrefix={arXiv}
}

@article{zhu2024irasim,
  title={{IRASim: A Fine-Grained World Model for Robot Manipulation}},
  author={Zhu, Fangqi and Wu, Hongtao and Guo, Song and Liu, Yuxiao and Cheang, Chilam and Kong, Tao},
  journal={arXiv preprint arXiv:2406.14540},
  year={2024},
  eprint={2406.14540},
  archivePrefix={arXiv}
}

@inproceedings{game,
  title={{Diffusion Models Are Real-Time Game Engines}},
  author={Valevski, Dani and Leviathan, Yaniv and Arar, Moab and Fruchter, Shlomi},
  booktitle={ICLR},
  year={2025},
  eprint={2408.14837},
  archivePrefix={arXiv}
}

@article{relap,
  title={{ReLAP: Latent Action Pretraining through Recurrent Video Prediction in JEPA Space}},
  author={Praveen, R. Gnana and Rouzbayani, Ali and Jiang, Zhiying and Roy, Bidhan},
  journal={arXiv preprint arXiv:2611.22077},
  year={2026},
  eprint={2611.22077},
  archivePrefix={arXiv}
}

@article{ego,
  title={{EgoLAM: Learning Latent Actions from Hand and Head Motion}},
  author={Ding, Ziyi and Wang, Yiwei and Wei, Zhongxing and Lai, Xianxin and Liu, Yechi and Huang, Xiaodi and Hou, Jinghua and Sun, Xiaoquan and Chen, Haijier and Liu, Zhe and others},
  journal={arXiv preprint arXiv:2611.27290},
  year={2026},
  eprint={2611.27290},
  archivePrefix={arXiv}
}

@inproceedings{tcn,
  title={{Time-Contrastive Networks: Self-Supervised Learning from Video}},
  author={Sermanet, Pierre and Lynch, Corey and Chebotar, Yevgen and Hsu, Jasmine and Jang, Eric and Schaal, Stefan and Levine, Sergey},
  booktitle={ICRA},
  year={2018},
  eprint={1704.06888},
  archivePrefix={arXiv}
}

@inproceedings{tcc,
  title={{Temporal Cycle-Consistency Learning}},
  author={Dwibedi, Debidatta and Aytar, Yusuf and Tompson, Jonathan and Sermanet, Pierre and Zisserman, Andrew},
  booktitle={CVPR},
  year={2019},
  eprint={1904.07846},
  archivePrefix={arXiv}
}

@article{mvplam,
  title={{MVP-LAM: Learning Action-Centric Latent Action via Cross-Viewpoint Reconstruction}},
  author={Lee, Jung Min and Lee, Dohyeok and Ju, Seokhun and Cho, Taehyun and Koo, Jin Woo and Zhao, Li and Hong, Sangwoo and Lee, Jungwoo},
  journal={arXiv preprint arXiv:2602.03668},
  year={2026},
  eprint={2602.03668},
  archivePrefix={arXiv}
}

@inproceedings{olaf,
  title={{Olaf-World: Orienting Latent Actions for Video World Modeling}},
  author={Jiang, Yuxin and Gu, Yuchao and Tsang, Ivor W. and Shou, Mike Zheng},
  booktitle={ICML},
  year={2026},
  eprint={2602.10104},
  archivePrefix={arXiv}
}

@article{conla,
  title={{ConLA: Contrastive Latent Action Learning from Human Videos for Robotic Manipulation}},
  author={Dai, Weisheng and Lan, Kai and Zhou, Jianyi and Zhao, Bo and Su, Xiu and Tong, Junwen and Guan, Weili and Yang, Shuo},
  journal={arXiv preprint arXiv:2602.00557},
  year={2026},
  eprint={2602.00557},
  archivePrefix={arXiv}
}

@article{clap,
  title={{CLAP: Contrastive Latent Action Pretraining for Learning Vision-Language-Action Models from Human Videos}},
  author={Zhang, Chubin and Wang, Jianan and Gao, Zifeng and Su, Yue and Dai, Tianru and Zhou, Cai and Lu, Jiwen and Tang, Yansong},
  journal={arXiv preprint arXiv:2601.04061},
  year={2026},
  eprint={2601.04061},
  archivePrefix={arXiv}
}

@inproceedings{shuffle,
  title={{Shuffle and Learn: Unsupervised Learning using Temporal Order Verification}},
  author={Misra, Ishan and Zitnick, C. Lawrence and Hebert, Martial},
  booktitle={ECCV},
  year={2016},
  eprint={1603.08561},
  archivePrefix={arXiv}
}

@inproceedings{odd,
  title={{Self-Supervised Video Representation Learning With Odd-One-Out Networks}},
  author={Fernando, Basura and Bilen, Hakan and Gavves, Efstratios and Gould, Stephen},
  booktitle={CVPR},
  year={2017},
  eprint={1611.06646},
  archivePrefix={arXiv}
}

@inproceedings{arrow,
  title={Learning and Using the Arrow of Time},
  author={Wei, Donglai and Lim, Joseph J. and Zisserman, Andrew and Freeman, William T.},
  booktitle={CVPR},
  year={2018}
}

@inproceedings{speednet,
  title={{SpeedNet: Learning the Speediness in Videos}},
  author={Benaim, Sagie and Ephrat, Ariel and Lang, Oran and Mosseri, Inbar and Freeman, William T. and Rubinstein, Michael and Irani, Michal and Dekel, Tali},
  booktitle={CVPR},
  year={2020},
  eprint={2004.06130},
  archivePrefix={arXiv}
}

@inproceedings{pace,
  title={{Self-supervised Video Representation Learning by Pace Prediction}},
  author={Wang, Jiangliu and Jiao, Jianbo and Liu, Yun-Hui},
  booktitle={ECCV},
  year={2020},
  eprint={2008.05861},
  archivePrefix={arXiv}
}

@article{additive,
  title={{Learning Additively Compositional Latent Actions for Embodied AI}},
  author={Wei, Hangxing and Chen, Xiaoyu and Zhang, Chuheng and Pearce, Tim and Chen, Jianyu and Lamb, Alex and Zhao, Li and Bian, Jiang},
  journal={arXiv preprint arXiv:2604.03340},
  year={2026},
  eprint={2604.03340},
  archivePrefix={arXiv}
}

@inproceedings{alam,
  title={{ALAM: Algebraically Consistent Latent Action Model for Vision-Language-Action Models}},
  author={Tang, Zuojin and Liu, Haoyun and Chang, Xinyuan and Wu, Changjie and Huo, Dongjie and Yang, Yandan and Liu, Bin and Cai, Zhejia and Xiong, Feng and Xu, Mu and others},
  booktitle={NeurIPS},
  year={2026},
  eprint={2605.10819},
  archivePrefix={arXiv}
}

@article{dola,
  title={{DOLA: Latent Action Representation Learning from Delta Observations}},
  author={Cui, Zichen Jeff and Zhou, Gaoyue and Rugery, Pierrick and Pan, Hengkai and Tan, Bowen and LeCun, Yann and Pinto, Lerrel},
  journal={arXiv preprint arXiv:2612.06391},
  year={2026},
  eprint={2612.06391},
  archivePrefix={arXiv}
}

@article{algebra,
  title={{Algebraic Consistency Alone Does Not Certify Temporal Structure in Latent Action Models}},
  author={Wen, Di and Zhang, Ruodi and Yang, Kailun and Peng, Kunyu},
  journal={arXiv preprint arXiv:2609.23478},
  year={2026},
  eprint={2609.23478},
  archivePrefix={arXiv}
}

@article{dila,
  title={{DiLA: Disentangled Latent Action World Models}},
  author={Zhang, Tianqiu and Lyu, Muyang and Zhang, Yufan and Fang, Fang and Wu, Si},
  journal={arXiv preprint arXiv:2605.15725},
  year={2026},
  eprint={2605.15725},
  archivePrefix={arXiv}
}

@article{state,
  title={{Learning Agent States for Latent Action Modeling}},
  author={Xie, Shaoan and Feng, Fan and Zhu, Peiyuan and Spirtes, Peter and Zhang, Kun},
  journal={arXiv preprint arXiv:2611.32017},
  year={2026},
  eprint={2611.32017},
  archivePrefix={arXiv}
}

@article{polar,
  title={{PoLAR: Factorizing Extent and Mode in Latent Actions for Robot Policy Learning}},
  author={Jeong, Youngjoon and Yu, Jihwan and Jo, Minsoo and Chun, Junha and Kim, Taesup},
  journal={arXiv preprint arXiv:2606.21139},
  year={2026},
  eprint={2606.21139},
  archivePrefix={arXiv}
}

@inproceedings{caron2021dino,
  title={{Emerging Properties in Self-Supervised Vision Transformers}},
  author={Caron, Mathilde and Touvron, Hugo and Misra, Ishan and J{\'e}gou, Herv{\'e} and Mairal, Julien and Bojanowski, Piotr and Joulin, Armand},
  booktitle={ICCV},
  year={2021},
  eprint={2104.14294},
  archivePrefix={arXiv}
}

@inproceedings{he2022mae,
  title={{Masked Autoencoders Are Scalable Vision Learners}},
  author={He, Kaiming and Chen, Xinlei and Xie, Saining and Li, Yanghao and Doll{\'a}r, Piotr and Girshick, Ross},
  booktitle={CVPR},
  year={2022},
  eprint={2111.06377},
  archivePrefix={arXiv}
}

@inproceedings{ijepa,
  title={{Self-Supervised Learning from Images with a Joint-Embedding Predictive Architecture}},
  author={Assran, Mahmoud and Duval, Quentin and Misra, Ishan and Bojanowski, Piotr and Vincent, Pascal and Rabbat, Michael and LeCun, Yann and Ballas, Nicolas},
  booktitle={CVPR},
  year={2023},
  eprint={2301.08243},
  archivePrefix={arXiv}
}

@inproceedings{radford2021clip,
  title={{Learning Transferable Visual Models From Natural Language Supervision}},
  author={Radford, Alec and Kim, Jong Wook and Hallacy, Chris and Ramesh, Aditya and Goh, Gabriel and Agarwal, Sandhini and Sastry, Girish and Askell, Amanda and Mishkin, Pamela and Clark, Jack and others},
  booktitle={ICML},
  year={2021},
  eprint={2103.00020},
  archivePrefix={arXiv}
}

@inproceedings{slowfast,
  title={{SlowFast Networks for Video Recognition}},
  author={Feichtenhofer, Christoph and Fan, Haoqi and Malik, Jitendra and He, Kaiming},
  booktitle={ICCV},
  year={2019},
  eprint={1812.03982},
  archivePrefix={arXiv}
}

@inproceedings{timesformer,
  title={{Is Space-Time Attention All You Need for Video Understanding?}},
  author={Bertasius, Gedas and Wang, Heng and Torresani, Lorenzo},
  booktitle={ICML},
  year={2021},
  eprint={2102.05095},
  archivePrefix={arXiv}
}

@inproceedings{tong2022videomae,
  title={{VideoMAE: Masked Autoencoders are Data-Efficient Learners for Self-Supervised Video Pre-Training}},
  author={Tong, Zhan and Song, Yibing and Wang, Jue and Wang, Limin},
  booktitle={NeurIPS},
  year={2022},
  eprint={2203.12602},
  archivePrefix={arXiv}
}

@inproceedings{videomae2,
  title={{VideoMAE V2: Scaling Video Masked Autoencoders with Dual Masking}},
  author={Wang, Limin and Huang, Bingkun and Zhao, Zhiyu and Tong, Zhan and He, Yinan and Wang, Yi and Wang, Yali and Qiao, Yu},
  booktitle={CVPR},
  year={2023},
  eprint={2303.16727},
  archivePrefix={arXiv}
}

@article{bardes2024vjepa,
  title={{Revisiting Feature Prediction for Learning Visual Representations from Video}},
  author={Bardes, Adrien and Garrido, Quentin and Ponce, Jean and Chen, Xinlei and Rabbat, Michael and LeCun, Yann and Assran, Mahmoud and Ballas, Nicolas},
  journal={Transactions on Machine Learning Research},
  year={2024},
  eprint={2404.08471},
  archivePrefix={arXiv}
}

@inproceedings{r3m,
  title={{R3M: A Universal Visual Representation for Robot Manipulation}},
  author={Nair, Suraj and Rajeswaran, Aravind and Kumar, Vikash and Finn, Chelsea and Gupta, Abhinav},
  booktitle={CoRL},
  year={2022},
  eprint={2203.12601},
  archivePrefix={arXiv}
}

@inproceedings{vip,
  title={{VIP: Towards Universal Visual Reward and Representation via Value-Implicit Pre-Training}},
  author={Ma, Yecheng Jason and Sodhani, Shagun and Jayaraman, Dinesh and Bastani, Osbert and Kumar, Vikash and Zhang, Amy},
  booktitle={ICLR},
  year={2023},
  eprint={2210.00030},
  archivePrefix={arXiv}
}

@inproceedings{voltron,
  title={{Language-Driven Representation Learning for Robotics}},
  author={Karamcheti, Siddharth and Nair, Suraj and Chen, Annie S. and Kollar, Thomas and Finn, Chelsea and Sadigh, Dorsa and Liang, Percy},
  booktitle={RSS},
  year={2023},
  eprint={2302.12766},
  archivePrefix={arXiv}
}

@article{vfmf,
  title={{VFMF: World Modeling by Forecasting Vision Foundation Model Features}},
  author={Boduljak, Gabrijel and Lan, Yushi and Rupprecht, Christian and Vedaldi, Andrea},
  journal={arXiv preprint arXiv:2512.11225},
  year={2025},
  eprint={2512.11225},
  archivePrefix={arXiv}
}

@inproceedings{twostream,
  title={{Two-Stream Convolutional Networks for Action Recognition in Videos}},
  author={Simonyan, Karen and Zisserman, Andrew},
  booktitle={NeurIPS},
  year={2014},
  eprint={1406.2199},
  archivePrefix={arXiv}
}

@inproceedings{tapir,
  title={{TAPIR: Tracking Any Point with Per-Frame Initialization and Temporal Refinement}},
  author={Doersch, Carl and Yang, Yi and Vecerik, Mel and Gokay, Dilara and Gupta, Ankush and Aytar, Yusuf and Carreira, Joao and Zisserman, Andrew},
  booktitle={ICCV},
  year={2023},
  eprint={2306.08637},
  archivePrefix={arXiv}
}

@inproceedings{cotracker,
  title={{CoTracker: It is Better to Track Together}},
  author={Karaev, Nikita and Rocco, Ignacio and Graham, Benjamin and Neverova, Natalia and Vedaldi, Andrea and Rupprecht, Christian},
  booktitle={ECCV},
  year={2024},
  eprint={2307.07635},
  archivePrefix={arXiv}
}

@inproceedings{wen2024atm,
  title={{Any-point Trajectory Modeling for Policy Learning}},
  author={Wen, Chuan and Lin, Xingyu and So, John and Chen, Kai and Dou, Qi and Gao, Yang and Abbeel, Pieter},
  booktitle={RSS},
  year={2024},
  eprint={2401.00025},
  archivePrefix={arXiv}
}

@article{law3d,
  title={{LAWM-3D: Learning 3D-Aware Latent Actions from Human Videos for Generalizable Robot World Models}},
  author={Yang, Jiarui and Zhang, Jiale and Li, Jiawei and Guo, Hang and Huang, Wen and Wang, Jinpeng and Liu, Peidong and Xia, Shu-Tao},
  journal={arXiv preprint arXiv:2608.05706},
  year={2026},
  eprint={2608.05706},
  archivePrefix={arXiv}
}

@article{unilarn,
  title={{UNILARN: Latent Action Pretraining with Dedicated RGB, Depth, and Unified RGB-Depth Supervision}},
  author={Govind, Manish Kumar and Reilly, Dominick and Wang, Pu and Le, Hieu and Das, Srijan},
  journal={arXiv preprint arXiv:2602.20231},
  year={2026},
  eprint={2602.20231},
  archivePrefix={arXiv}
}

@article{geo,
  title={{GeoLAM: Learning Geometry-Grounded Latent Actions from Unlabeled Human Videos}},
  author={Xie, Yifan and Tian, Hekun and Liu, Jinkun and Wang, YuAn and Sun, Qiao and Ding, Wenbo},
  journal={arXiv preprint arXiv:2609.17099},
  year={2026},
  eprint={2609.17099},
  archivePrefix={arXiv}
}

@inproceedings{teed2020raft,
  title={{RAFT: Recurrent All-Pairs Field Transforms for Optical Flow}},
  author={Teed, Zachary and Deng, Jia},
  booktitle={ECCV},
  year={2020},
  eprint={2003.12039},
  archivePrefix={arXiv}
}

@inproceedings{yang2024depthv2,
  title={{Depth Anything V2}},
  author={Yang, Lihe and Kang, Bingyi and Huang, Zilong and Zhao, Zhen and Xu, Xiaogang and Feng, Jiashi and Zhao, Hengshuang},
  booktitle={NeurIPS},
  year={2024},
  eprint={2406.09414},
  archivePrefix={arXiv}
}

@inproceedings{hu2022lora,
  title={{LoRA: Low-Rank Adaptation of Large Language Models}},
  author={Hu, Edward J. and Shen, Yelong and Wallis, Phillip and Allen-Zhu, Zeyuan and Li, Yuanzhi and Wang, Shean and Wang, Lu and Chen, Weizhu},
  booktitle={ICLR},
  year={2022},
  eprint={2106.09685},
  archivePrefix={arXiv}
}

@article{li2026qwenembedding,
  title={{Qwen3-VL-Embedding and Qwen3-VL-Reranker: A Unified Framework for State-of-the-Art Multimodal Retrieval and Ranking}},
  author={Li, Mingxin and Zhang, Yanzhao and Long, Dingkun and Chen, Keqin and Song, Sibo and Bai, Shuai and Yang, Zhibo and Xie, Pengjun and Yang, An and Liu, Dayiheng and others},
  journal={arXiv preprint arXiv:2601.04720},
  year={2026},
  eprint={2601.04720},
  archivePrefix={arXiv}
}

@inproceedings{procgen,
  title={{Leveraging Procedural Generation to Benchmark Reinforcement Learning}},
  author={Cobbe, Karl and Hesse, Christopher and Hilton, Jacob and Schulman, John},
  booktitle={ICML},
  year={2020},
  eprint={1912.01588},
  archivePrefix={arXiv}
}

@inproceedings{libero,
  title={{LIBERO: Benchmarking Knowledge Transfer for Lifelong Robot Learning}},
  author={Liu, Bo and Zhu, Yifeng and Gao, Chongkai and Feng, Yihao and Liu, Qiang and Zhu, Yuke and Stone, Peter},
  booktitle={NeurIPS},
  year={2023},
  eprint={2306.03310},
  archivePrefix={arXiv}
}

@inproceedings{droid,
  title={{DROID: A Large-Scale In-The-Wild Robot Manipulation Dataset}},
  author={Khazatsky, Alexander and Pertsch, Karl and Nair, Suraj and Balakrishna, Ashwin and Dasari, Sudeep and Karamcheti, Siddharth and Nasiriany, Soroush and Srirama, Mohan Kumar and Chen, Lawrence Yunliang and Ellis, Kirsty and others},
  booktitle={RSS},
  year={2024},
  eprint={2403.12945},
  archivePrefix={arXiv}
}

@article{spatialvid,
  title={{SpatialVID: A Large-Scale Video Dataset with Spatial Annotations}},
  author={Wang, Jiahao and Yuan, Yufeng and Zheng, Rujie and Lin, Youtian and Gao, Jian and Chen, Lin-Zhuo and Bao, Yajie and Zhang, Yi and Zeng, Chang and Zhou, Yanxi and others},
  journal={arXiv preprint arXiv:2509.09676},
  year={2025},
  eprint={2509.09676},
  archivePrefix={arXiv}
}

@article{dmlab,
  title={{DeepMind Lab}},
  author={Beattie, Charles and Leibo, Joel Z. and Teplyashin, Denis and Ward, Tom and Wainwright, Marcus and K{\"u}ttler, Heinrich and Lefrancq, Andrew and Green, Simon and Vald{\'e}s, V{\'i}ctor and Sadik, Amir and others},
  journal={arXiv preprint arXiv:1612.03801},
  year={2016},
  eprint={1612.03801},
  archivePrefix={arXiv}
}

@inproceedings{habitat,
  title={{Habitat: A Platform for Embodied AI Research}},
  author={Savva, Manolis and Kadian, Abhishek and Maksymets, Oleksandr and Zhao, Yili and Wijmans, Erik and Jain, Bhavana and Straub, Julian and Liu, Jia and Koltun, Vladlen and Malik, Jitendra and others},
  booktitle={ICCV},
  year={2019},
  eprint={1904.01201},
  archivePrefix={arXiv}
}

@inproceedings{nuscenes,
  title={{nuScenes: A Multimodal Dataset for Autonomous Driving}},
  author={Caesar, Holger and Bankiti, Varun and Lang, Alex H. and Vora, Sourabh and Liong, Venice Erin and Xu, Qiang and Krishnan, Anush and Pan, Yu and Baldan, Giancarlo and Beijbom, Oscar},
  booktitle={CVPR},
  year={2020},
  eprint={1903.11027},
  archivePrefix={arXiv}
}

@inproceedings{metaworld,
  title={{Meta-World: A Benchmark and Evaluation for Multi-Task and Meta Reinforcement Learning}},
  author={Yu, Tianhe and Quillen, Deirdre and He, Zhanpeng and Julian, Ryan and Hausman, Karol and Finn, Chelsea and Levine, Sergey},
  booktitle={CoRL},
  year={2019},
  eprint={1910.10897},
  archivePrefix={arXiv}
}

@inproceedings{adamw,
  title={{Decoupled Weight Decay Regularization}},
  author={Loshchilov, Ilya and Hutter, Frank},
  booktitle={ICLR},
  year={2019},
  eprint={1711.05101},
  archivePrefix={arXiv}
}

@article{calvin,
  title={{CALVIN: A Benchmark for Language-Conditioned Policy Learning for Long-Horizon Robot Manipulation Tasks}},
  author={Mees, Oier and Hermann, Lukas and Rosete-Beas, Erick and Burgard, Wolfram},
  journal={IEEE Robotics and Automation Letters},
  year={2022},
  eprint={2112.03227},
  archivePrefix={arXiv}
}

@article{agibot,
  title={{AgiBot World Colosseo: A Large-scale Manipulation Platform for Scalable and Intelligent Embodied Systems}},
  author={{AgiBot World Contributors}},
  journal={arXiv preprint arXiv:2503.06669},
  year={2025},
  eprint={2503.06669},
  archivePrefix={arXiv}
}

@inproceedings{sth,
  title={{The ``Something Something'' Video Database for Learning and Evaluating Visual Common Sense}},
  author={Goyal, Raghav and Kahou, Samira Ebrahimi and Michalski, Vincent and Materzy{\'n}ska, Joanna and Westphal, Susanne and Kim, Heuna and Haenel, Valentin and Fruend, Ingo and Yianilos, Peter and Mueller-Freitag, Moritz and others},
  booktitle={ICCV},
  year={2017},
  eprint={1706.04261},
  archivePrefix={arXiv}
}

@inproceedings{egodex,
  title={{EgoDex: Learning Dexterous Manipulation from Large-Scale Egocentric Video}},
  author={Hoque, Ryan and Huang, Peide and Yoon, David J. and Sivapurapu, Mouli and Zhang, Jian},
  booktitle={ICLR},
  year={2026},
  eprint={2505.11709},
  archivePrefix={arXiv}
}

@article{ale,
  title={{The Arcade Learning Environment: An Evaluation Platform for General Agents}},
  author={Bellemare, Marc G. and Naddaf, Yavar and Veness, Joel and Bowling, Michael},
  journal={Journal of Artificial Intelligence Research},
  year={2013},
  eprint={1207.4708},
  archivePrefix={arXiv}
}

@article{mmd,
  title={A Kernel Two-Sample Test},
  author={Gretton, Arthur and Borgwardt, Karsten M. and Rasch, Malte J. and Sch{\"o}lkopf, Bernhard and Smola, Alexander},
  journal={Journal of Machine Learning Research},
  volume={13},
  pages={723--773},
  year={2012}
}

@article{rlbench,
  title={{RLBench: The Robot Learning Benchmark \& Learning Environment}},
  author={James, Stephen and Ma, Zicong and Arrojo, David Rovick and Davison, Andrew J.},
  journal={IEEE Robotics and Automation Letters},
  year={2020},
  eprint={1909.12271},
  archivePrefix={arXiv}
}

@inproceedings{robocasa,
  title={{RoboCasa: Large-Scale Simulation of Everyday Tasks for Generalist Robots}},
  author={Nasiriany, Soroush and Maddukuri, Abhiram and Zhang, Lance and Parikh, Adeet and Lo, Aaron and Joshi, Abhishek and Mandlekar, Ajay and Zhu, Yuke},
  booktitle={RSS},
  year={2024},
  eprint={2406.02523},
  archivePrefix={arXiv}
}

@inproceedings{mutex,
  title={{MUTEX: Learning Unified Policies from Multimodal Task Specifications}},
  author={Shah, Rutav and Mart{\'i}n-Mart{\'i}n, Roberto and Zhu, Yuke},
  booktitle={CoRL},
  year={2023},
  eprint={2309.14320},
  archivePrefix={arXiv}
}

@article{robosuite,
  title={{robosuite: A Modular Simulation Framework and Benchmark for Robot Learning}},
  author={Zhu, Yuke and Wong, Josiah and Mandlekar, Ajay and Mart{\'i}n-Mart{\'i}n, Roberto and Joshi, Abhishek and Lin, Kevin and Maddukuri, Abhiram and Nasiriany, Soroush and Zhu, Yifeng},
  journal={arXiv preprint arXiv:2009.12293},
  year={2020},
  eprint={2009.12293},
  archivePrefix={arXiv}
}

@misc{desk,
  title={{RoboDesk}: A Multi-Task Reinforcement Learning Benchmark},
  author={Kannan, Harini and Hafner, Danijar and Finn, Chelsea and Erhan, Dumitru},
  howpublished={\href{https://github.com/google-research/robodesk}{Google Research, GitHub repository}},
  year={2021}
}

@article{arkit,
  title={{ARKitScenes: A Diverse Real-World Dataset For 3D Indoor Scene Understanding Using Mobile RGB-D Data}},
  author={Baruch, Gilad and Chen, Zhuoyuan and Dehghan, Afshin and Dimry, Tal and Feigin, Yuri and Fu, Peter and Gebauer, Thomas and Joffe, Brandon and Kurz, Daniel and Schwartz, Arik and others},
  journal={arXiv preprint arXiv:2111.08897},
  year={2021},
  eprint={2111.08897},
  archivePrefix={arXiv}
}

@article{re10k,
  title={{Stereo Magnification: Learning View Synthesis using Multiplane Images}},
  author={Zhou, Tinghui and Tucker, Richard and Flynn, John and Fyffe, Graham and Snavely, Noah},
  journal={ACM Transactions on Graphics},
  year={2018},
  eprint={1805.09817},
  archivePrefix={arXiv}
}

@inproceedings{teco,
  title={{Temporally Consistent Transformers for Video Generation}},
  author={Yan, Wilson and Hafner, Danijar and James, Stephen and Abbeel, Pieter},
  booktitle={ICML},
  year={2023}
}

@article{vizdoom,
  title={{ViZDoom Competitions: Playing Doom from Pixels}},
  author={Wydmuch, Marek and Kempka, Micha{\l} and Ja{\'s}kowski, Wojciech},
  journal={IEEE Transactions on Games},
  volume={11},
  number={3},
  pages={248--259},
  year={2019},
  doi={10.1109/TG.2018.2877047}
}
\bibliographystyle{icml2027}

\appendix
\onecolumn
\raggedbottom
\setlength{\intextsep}{6pt}
\setlength{\floatsep}{8pt}
\makeatletter
\setlength{\@fptop}{0pt}
\setlength{\@fpsep}{12pt}
\setlength{\@fpbot}{0pt plus 1fil}
\makeatother
\section{Training and Evaluation Details}
\small
\label{app:hparams}
Table~\ref{tab:notation} summarizes the notation used in the method, and Table~\ref{tab:hparams} lists the training settings for the three encoders. We keep the pretrained weights and the random projection fixed. For DINOv2-L, we center-crop each image to a square, resize to $224\times224$ pixels, and add a learned 1,024-dimensional embedding for each frame position. A single classification token and all 512 patch tokens pass through 24 transformer blocks. For V-JEPA~2, we average the patch features of a two-frame video. For Qwen3-VL-Embedding-8B~\citep{li2026qwenembedding} (denoted Qwen3-VL-8B), we resize each square crop to $256\times256$ pixels and apply the adapters to the language model. We provide both images with a prompt to describe the action and take the last non-padding token.

\begin{table}[!ht]
\centering
\caption{\textbf{Summary of notation.} Symbols used in Section~3 and Appendix~\ref{app:hparams}.}
\label{tab:notation}
\vskip 0.08in
\small
\setlength{\tabcolsep}{5pt}
\renewcommand{\arraystretch}{1.04}
\begin{tabularx}{\textwidth}{lL}
\toprule
\rowcolor{TableHead}
\bfseries Symbol & \bfseries Meaning \\
\midrule
$(f_0, f_1)$ & Ordered RGB frame pair from an unlabeled video \\
\rowcolor{TableStripe}
$E_\theta(f_i, f_j)$ & Shared adapted backbone encoding frame pair $(f_i, f_j)$ \\
$W,\; c_s$ & Fixed random projection matrix and state-branch bias \\
\rowcolor{TableStripe}
$a_{ij},\; b_{ij}$ & Projected motion and state sub-vectors for ordered pair $(f_i, f_j)$ \\
$v,\; s$ & Antisymmetric motion branch $a_{01}-a_{10}\in\mathbb R^{d_v}$ and forward state branch $b_{01}\in\mathbb R^{d_s}$ \\
\rowcolor{TableStripe}
$\hat v,\; \hat s$ & Unit-normalized motion and state branches (zero vectors left unchanged) \\
$\gamma,\; h$ & Motion scaling factor ($\gamma=2$) and unit-norm latent action $h\in\mathbb R^{d}$ ($d=d_v+d_s$) \\
\rowcolor{TableStripe}
$A,\; P,\; H$ & Original pair, augmented positive view, and same-video negative pair \\
$u,\; \epsilon_t,\; \alpha_t$ & Optical flow field, warped random texture, and pixel-wise blending strength \\
\rowcolor{TableStripe}
$F_A,\; F_H,\; q_f$ & Pooled $8\times8$ flow fields of $A$ and $H$ and their normalized flow similarity \\
$p_f,\; p_e,\; r,\; w$ & Repeat-action scores from flow and features, schedule weight $r$, and negative weight $w$ \\
\rowcolor{TableStripe}
$\tau,\; \mathcal L_{\rm match}(g)$ & Contrastive temperature ($\tau=0.07$) and weighted InfoNCE loss on unit feature $g$ \\
$z_t,\; \Delta_{\rm track},\; \Delta_{\rm fixed}$ & Log relative disparity at frame $t$, flow-tracked depth change, and fixed-pixel depth change \\
\rowcolor{TableStripe}
$D_k,\; y_k,\; d_k,\; e_k$ & Linear prediction head, standardized target, target dimension, and MSE for $k\in\{\mathrm{flow},\mathrm{depth}\}$ \\
$\mathcal L_{\rm flow},\; \mathcal L_{\rm depth},\; \mathcal L$ & Auxiliary flow loss, relative depth loss, and total training objective \\
\bottomrule
\end{tabularx}
\end{table}

\begin{table}[!ht]
\centering
\caption{\textbf{Training settings.} The parameter counts refer to the low-rank adapters alone.}
\label{tab:hparams}
\vskip 0.08in
\resizebox{\textwidth}{!}{\begin{tabular}{ll}
\toprule
\rowcolor{TableHead}
\bfseries Hyperparameter & \bfseries Value \\
\midrule
Video data & 164,640 training records and 3,360 validation records, each with two frame pairs \\
\rowcolor{TableStripe}
Optimizer & AdamW~\citep{adamw}, learning rate $10^{-4}$ ($3\times$ for the linear heads), 500 warmup steps, cosine decay \\
Training & 10,000 steps, effective batch size 16, contrastive temperature $0.07$ \\
\rowcolor{TableStripe}
LoRA~\citep{hu2022lora} & Rank 16, $\alpha=32$, dropout 0.05 \\
Adapter parameters & V-JEPA~2-L 8.47M, DINOv2-L 7.08M, Qwen3-VL-8B 43.65M \\
\rowcolor{TableStripe}
Fixed projection & $1024 \to 640$ for V-JEPA~2-L and DINOv2-L, $4096 \to 640$ for Qwen3-VL-8B \\
Action vector & $d=640$ ($d_v=384$ motion and $d_s=256$ state coordinates), motion scale $\gamma=2$ before joint normalization \\
\rowcolor{TableStripe}
Linear prediction heads & Flow $384 \to 138$ and relative depth change $384 \to 128$, both used only during training \\
Texture strength & $[0.6,1.0]$ outside moving regions, $[0.2,0.7]$ inside, capped at the outside strength \\
\rowcolor{TableStripe}
World model (Appendix~\ref{app:rollouts}) & AdaWorld with rank-128 LoRA, 19,946 clips including 3,000 from CALVIN, 20,000 steps \\
\bottomrule
\end{tabular}}
\end{table}

\paragraph{Training videos.}
The 168,000 records include robot demonstrations from CALVIN~\citep{calvin}, AgiBot World~\citep{agibot}, DROID~\citep{droid}, and LIBERO~\citep{libero}.
Human interactions come from Something-Something V2~\citep{sth} and EgoDex~\citep{egodex}. The remaining sources are SpatialVID~\citep{spatialvid}, Minecraft videos from VPT~\citep{vpt}, and Atari gameplay~\citep{ale}.

\paragraph{Matching across views.}
In Eq.~\eqref{eq:texture}, we use color-augmented frames in $[-1,1]$, bilinear texture sampling with reflection at the image boundary, and clipping to $[-1,1]$ after blending.
For Eq.~\eqref{eq:nce}, $B$ is the microbatch size (two for DINOv2-L and V-JEPA~2). We accumulate gradients over eight microbatches for these encoders. We hold the negative weights fixed during backpropagation.

\paragraph{Weighting repeated actions.}
We compute Eq.~\eqref{eq:flow_similarity} on flattened flow grids in units of pixels at $256\times256$ resolution.
We also measure the cosine similarity between the action vectors for $A$ and $H$. To check whether the similarity persists under augmentation, we compare $\{A,P\}$ with $\{H,H'\}$, where $H'$ is a noisy view of $H$. We use the negative squared maximum mean discrepancy~\citep{mmd} between the two sets of vectors with a Gaussian kernel of variance 0.5.
We standardize the three scores over a window of up to 4,096 recent examples and take the smaller of the two encoder scores to require agreement across views.

We fit generalized Pareto distributions to flow scores above the 75th percentile and combined encoder scores above the 80th percentile.
The fitted cumulative probabilities of the excesses give scores $p_f$ and $p_e$, set to zero below their thresholds.
When both standardized encoder scores are positive, we also compute their squared Mahalanobis distance $D^2$ from the recent mean. We take the larger of $p_e$ and $(D^2-5.99)/(9.21-5.99)$ clipped to $[0,1]$.
In Eq.~\eqref{eq:weight}, $r$ increases linearly from 0 at step 1,000 to 1 at step 5,000 and stays fixed outside this interval.
Until we have 512 examples, we use flow alone, decreasing $w$ linearly from 1 to 0 as flow similarity rises from 0.5 to 0.75, with clipping at both ends.

\paragraph{Changes in relative depth.}
We estimate optical flow with RAFT-Large~\citep{teed2020raft} and relative disparity maps $d_0,d_1$ with Depth Anything~V2-Small~\citep{yang2024depthv2}. We resize $d_0,d_1$ to $32\times32$ and use the median disparity of the first frame as a common scale, $m=\max(\operatorname{median}(d_0),10^{-3})$.
We write $z_t(x)=\log(d_t(x)/m+0.1)$ for the resulting log disparity at pixel $x$.
We bilinearly interpolate the $8\times8$ flow grid to the same resolution and express the displacement $u(x)$ in the coordinates of the disparity maps.
For Eq.~\eqref{eq:depth}, we sample $z_1$ by bilinear interpolation and clamp positions outside the image to its boundary.

\paragraph{Preparing prediction targets.}
The 138 flow targets comprise 64 two-dimensional cell averages on an $8\times8$ grid, an eight-bin direction histogram and two mean displacements. We group the 64 cell displacements by direction, sum magnitudes within each of the eight bins and divide by eight, and multiply the two mean displacements by four. Pooling $\Delta_{\rm track}$ and $\Delta_{\rm fixed}$ on an $8\times8$ grid gives 128 relative depth targets.
Before standardizing each target coordinate, we apply $\operatorname{sign}(x)\log(1+c|x|)$ with $c=1$ for flow and $c=4$ for changes in relative depth.
By default, we estimate normalization statistics on 20,000 records from the full cache. We compute separate targets for $A$ and $H$; view $P$ shares the targets of $A$ unless the foreground was shifted, in which case $P$ is omitted from both prediction losses. Errors are averaged by view type to obtain $\mathcal L_{\rm flow}$ and $\mathcal L_{\rm depth}$. If a batch has no eligible $P$, the flow loss keeps a zero third term and the depth loss averages only $A$ and $H$.

\paragraph{Motion tests.}
For Figure~\ref{fig:phys}, we use up to 180 clips each from LIBERO, RLBench, SpatialVID, ARKitScenes and RE10K. For the cross-scene comparison, we sample up to 500 test transitions above the 35th percentile of translation magnitude. We compare pairs from different scenes with action cosine above 0.85 or below $-0.5$, using the motion component for our method and the full vector for OnlyAct. SpatialVID has too few such pairs.

\normalsize
\section{Action Prediction by Dataset}
\begingroup
\setlength{\intextsep}{6pt}
\small
\label{app:perds}
The nine manipulation datasets are LIBERO~\citep{libero}, DROID and its IPRL split~\citep{droid}, RLBench~\citep{rlbench}, RoboCasa~\citep{robocasa}, MetaWorld~\citep{metaworld}, MUTEX~\citep{mutex}, robosuite~\citep{robosuite}, and RoboDesk~\citep{desk}.
Navigation uses SpatialVID~\citep{spatialvid}, ARKitScenes~\citep{arkit}, and RealEstate10K (RE10K)~\citep{re10k}.
We reserve demonstrations within scenes for testing on LIBERO and RLBench and entire scene groups elsewhere. Following OnlyAct~\citep{onlyact2026}, we exclude nearly constant action coordinates, then pool squared errors and target variances over the remaining coordinates to compute $R^2$. We report macro-F1 over 15 actions in Procgen~\citep{procgen}. We average three probes per dataset (Tables~\ref{tab:action_summary}--\ref{tab:perds_cross}).

\begin{table}[!ht]
\centering
\caption{\textbf{Action prediction by domain.} Adapted models show the mean and sample standard deviation over three training seeds.}
\label{tab:action_summary}
\fontsize{8}{9.6}\selectfont
\setlength{\tabcolsep}{2pt}
\renewcommand{\arraystretch}{1.03}
\begin{tabularx}{\textwidth}{LC{38pt}*{5}{C{70pt}}}
\toprule
\rowcolor{TableHead}
\bfseries Encoder & \bfseries Method & \bfseries All (12) & \bfseries w/o RoboCasa & \bfseries Manipulation (9) & \bfseries Navigation (3) & \bfseries Procgen \\
\midrule
 & Frozen & 0.1219 & 0.1556 & 0.1850 & $-$0.0676 & 0.1376 \\
\rowcolor{TableStripe}
 & OnlyAct & $0.1513\pm0.0197$ & $0.1618\pm0.0201$ & $0.1795\pm0.0220$ & $0.0667\pm0.0156$ & $0.1202\pm0.0103$ \\
\rowcolor{TableFocus}
\multirow{-3}{*}{\textbf{DINOv2-L}} & \textbf{Ours} & $\mathbf{0.5085\pm0.0071}$ & $\mathbf{0.5290\pm0.0052}$ & $\mathbf{0.4648\pm0.0053}$ & $\mathbf{0.6397\pm0.0167}$ & $\mathbf{0.2136\pm0.0106}$ \\
\midrule
 & Frozen & 0.3468 & 0.4127 & 0.2883 & 0.5223 & 0.1432 \\
\rowcolor{TableStripe}
 & OnlyAct & $0.4912\pm0.0064$ & $0.5073\pm0.0075$ & $0.4627\pm0.0071$ & $0.5769\pm0.0093$ & $\mathbf{0.1986\pm0.0043}$ \\
\rowcolor{TableFocus}
\multirow{-3}{*}{\textbf{V-JEPA~2}} & \textbf{Ours} & $\mathbf{0.5418\pm0.0065}$ & $\mathbf{0.5612\pm0.0056}$ & $\mathbf{0.4793\pm0.0072}$ & $\mathbf{0.7291\pm0.0067}$ & $0.1851\pm0.0034$ \\
\bottomrule
\end{tabularx}
\end{table}

\begin{table}[!ht]
\centering
\caption{\textbf{Action prediction by dataset (mean $\pm$ SD).} Gain is our full method minus OnlyAct, computed before rounding.}
\label{tab:perds_adapted}
\fontsize{8}{9.0}\selectfont
\setlength{\tabcolsep}{1.8pt}
\begin{tabularx}{\textwidth}{LC{65pt}C{65pt}C{33pt}*{3}{C{65pt}}C{33pt}}
\toprule
 & \multicolumn{3}{c}{\bfseries DINOv2-L} & \multicolumn{4}{c}{\bfseries V-JEPA~2} \\
\cmidrule(lr){2-4}\cmidrule(lr){5-8}
\rowcolor{TableHead}
\bfseries Dataset & \bfseries OnlyAct & \bfseries Ours & \bfseries Gain & \bfseries OnlyAct & \bfseries Ours, flow only & \bfseries Ours & \bfseries Gain \\
\midrule
LIBERO & $0.473\pm0.030$ & $\mathbf{0.654\pm0.012}$ & $+0.181$ & $0.634\pm0.013$ & $0.631\pm0.008$ & $\mathbf{0.642\pm0.014}$ & $+0.009$ \\
\rowcolor{TableStripe}
DROID & $-0.075\pm0.024$ & $\mathbf{0.140\pm0.029}$ & $+0.215$ & $0.189\pm0.004$ & $0.190\pm0.007$ & $\mathbf{0.194\pm0.010}$ & $+0.004$ \\
RLBench & $0.378\pm0.030$ & $\mathbf{0.563\pm0.011}$ & $+0.185$ & $0.571\pm0.005$ & $0.567\pm0.006$ & $\mathbf{0.574\pm0.012}$ & $+0.003$ \\
\rowcolor{TableStripe}
RoboCasa & $0.036\pm0.016$ & $\mathbf{0.283\pm0.029}$ & $+0.247$ & $0.315\pm0.030$ & $0.286\pm0.048$ & $\mathbf{0.328\pm0.021}$ & $+0.014$ \\
DROID-IPRL & $-0.005\pm0.035$ & $\mathbf{0.284\pm0.005}$ & $+0.289$ & $0.286\pm0.012$ & $\mathbf{0.309\pm0.001}$ & $0.305\pm0.004$ & $+0.019$ \\
\rowcolor{TableStripe}
MetaWorld & $-0.076\pm0.015$ & $\mathbf{0.342\pm0.029}$ & $+0.418$ & $0.334\pm0.032$ & $\mathbf{0.369\pm0.035}$ & $0.365\pm0.023$ & $+0.030$ \\
MUTEX & $0.279\pm0.006$ & $\mathbf{0.604\pm0.017}$ & $+0.325$ & $0.570\pm0.009$ & $\mathbf{0.593\pm0.012}$ & $0.588\pm0.010$ & $+0.019$ \\
\rowcolor{TableStripe}
robosuite & $0.288\pm0.049$ & $\mathbf{0.708\pm0.007}$ & $+0.421$ & $0.695\pm0.010$ & $0.717\pm0.009$ & $\mathbf{0.726\pm0.003}$ & $+0.031$ \\
RoboDesk & $0.316\pm0.022$ & $\mathbf{0.603\pm0.014}$ & $+0.287$ & $0.571\pm0.005$ & $0.587\pm0.004$ & $\mathbf{0.592\pm0.008}$ & $+0.021$ \\
\midrule
\rowcolor{TableStripe}
SpatialVID & $0.273\pm0.031$ & $\mathbf{0.612\pm0.035}$ & $+0.338$ & $0.544\pm0.009$ & $0.680\pm0.009$ & $\mathbf{0.686\pm0.020}$ & $+0.143$ \\
ARKitScenes & $-0.041\pm0.027$ & $\mathbf{0.624\pm0.009}$ & $+0.666$ & $0.579\pm0.018$ & $0.738\pm0.020$ & $\mathbf{0.753\pm0.005}$ & $+0.174$ \\
\rowcolor{TableStripe}
RE10K & $-0.032\pm0.016$ & $\mathbf{0.683\pm0.022}$ & $+0.715$ & $0.609\pm0.018$ & $0.730\pm0.009$ & $\mathbf{0.748\pm0.001}$ & $+0.140$ \\
\midrule
Procgen (F1) & $0.120\pm0.010$ & $\mathbf{0.214\pm0.011}$ & $+0.093$ & $\mathbf{0.199\pm0.004}$ & $0.184\pm0.003$ & $0.185\pm0.003$ & $-0.014$ \\
\midrule
\rowcolor{TableStripe}
Manipulation (9) & $0.1795\pm0.0220$ & $\mathbf{0.4648\pm0.0053}$ & $+0.2853$ & $0.4627\pm0.0071$ & $0.4720\pm0.0122$ & $\mathbf{0.4793\pm0.0072}$ & $+0.0167$ \\
Navigation (3) & $0.0667\pm0.0156$ & $\mathbf{0.6397\pm0.0167}$ & $+0.5731$ & $0.5769\pm0.0093$ & $0.7158\pm0.0080$ & $\mathbf{0.7291\pm0.0067}$ & $+0.1522$ \\
\rowcolor{TableFocus}
All (12) & $0.1513\pm0.0197$ & $\mathbf{0.5085\pm0.0071}$ & $+0.3572$ & $0.4912\pm0.0064$ & $0.5330\pm0.0075$ & $\mathbf{0.5418\pm0.0065}$ & $+0.0505$ \\
\bottomrule
\end{tabularx}
\end{table}

\begin{table}[!ht]
\centering
\caption{\textbf{Additional action representations.} We probe AdaWorld and DreamDojo checkpoints from \citet{onlyact2026} and test flow and depth change separately and together. Qwen3-VL-8B and DINOv2-L without prediction heads use seed~0.}
\label{tab:perds_cross}
\fontsize{8}{9.0}\selectfont
\setlength{\tabcolsep}{1.5pt}
\begin{tabularx}{\textwidth}{LC{29pt}C{39pt}C{43pt}C{39pt}C{37pt}C{30pt}C{30pt}C{30pt}C{32pt}C{28pt}C{39pt}}
\toprule
 & \multicolumn{3}{c}{\bfseries OnlyAct baselines} & \multicolumn{2}{c}{\bfseries Frozen} & \multicolumn{3}{c}{\bfseries Prediction targets} & \multicolumn{2}{c}{\bfseries Qwen3-VL} & \bfseries DINOv2-L \\
\cmidrule(lr){2-4}\cmidrule(lr){5-6}\cmidrule(lr){7-9}\cmidrule(lr){10-11}\cmidrule(lr){12-12}
\rowcolor{TableHead}
\bfseries Dataset & \bfseries Random & \bfseries AdaWorld & \bfseries DreamDojo & \bfseries DINOv2-L & \bfseries V-JEPA~2 & \bfseries Depth & \bfseries Flow & \bfseries Both & \bfseries OnlyAct & \bfseries Ours & \bfseries No heads \\
\midrule
LIBERO & $-$0.032 & 0.199 & 0.324 & 0.668 & 0.718 & 0.175 & 0.445 & 0.463 & 0.421 & 0.585 & 0.611 \\
\rowcolor{TableStripe}
DROID & $-$0.112 & 0.011 & 0.071 & $-$0.326 & $-$0.138 & $-$0.007 & 0.062 & 0.056 & $-$0.093 & 0.015 & 0.100 \\
RLBench & $-$0.021 & 0.136 & 0.246 & 0.585 & 0.557 & 0.092 & 0.324 & 0.336 & 0.339 & 0.478 & 0.545 \\
\rowcolor{TableStripe}
RoboCasa & $-$0.099 & $-$0.154 & 0.034 & $-$0.249 & $-$0.378 & 0.061 & $-$5.091 & $-$6.365 & 0.072 & 0.133 & 0.276 \\
DROID-IPRL & $-$0.094 & 0.009 & 0.162 & $-$0.020 & 0.187 & 0.003 & 0.144 & 0.118 & $-$0.040 & 0.137 & 0.232 \\
\rowcolor{TableStripe}
MetaWorld & $-$0.062 & $-$0.045 & 0.156 & $-$0.194 & 0.150 & 0.220 & 0.288 & 0.299 & $-$0.089 & $-$0.033 & 0.331 \\
MUTEX & $-$0.158 & 0.191 & 0.425 & 0.334 & 0.528 & 0.239 & 0.472 & 0.465 & 0.179 & 0.287 & 0.582 \\
\rowcolor{TableStripe}
robosuite & $-$0.093 & 0.121 & 0.319 & 0.313 & 0.450 & 0.198 & 0.555 & 0.560 & 0.154 & 0.431 & 0.669 \\
RoboDesk & $-$0.072 & 0.170 & 0.268 & 0.554 & 0.520 & 0.387 & 0.536 & 0.564 & 0.297 & 0.452 & 0.577 \\
\midrule
\rowcolor{TableStripe}
SpatialVID & $-$0.092 & 0.108 & 0.266 & $-$0.190 & 0.304 & 0.414 & 0.587 & 0.586 & 0.235 & 0.399 & 0.380 \\
ARKitScenes & $-$0.090 & 0.006 & 0.087 & 0.330 & 0.666 & 0.135 & 0.482 & 0.486 & 0.046 & 0.587 & 0.287 \\
\rowcolor{TableStripe}
RE10K & $-$0.074 & 0.046 & 0.173 & $-$0.343 & 0.596 & 0.301 & 0.717 & 0.713 & $-$0.099 & 0.260 & 0.403 \\
\midrule
Procgen (F1) & 0.073 & 0.063 & 0.092 & 0.138 & 0.143 & 0.094 & 0.102 & 0.109 & 0.159 & 0.160 & 0.217 \\
\midrule
\rowcolor{TableStripe}
Manipulation (9) & $-$0.083 & 0.071 & 0.223 & 0.185 & 0.288 & 0.152 & $-$0.252 & $-$0.389 & 0.138 & 0.276 & 0.436 \\
Navigation (3) & $-$0.085 & 0.053 & 0.175 & $-$0.068 & 0.522 & 0.283 & 0.595 & 0.595 & 0.061 & 0.415 & 0.357 \\
\rowcolor{TableStripe}
Excl.\ RoboCasa & $-$0.0818 & 0.0866 & 0.2271 & 0.1556 & 0.4127 & 0.1961 & 0.4193 & 0.4225 & 0.1226 & 0.3270 & 0.4287 \\
\rowcolor{TableFocus}
All (12) & $-$0.0833 & 0.0665 & 0.2109 & 0.1219 & 0.3468 & 0.1848 & $-$0.0399 & $-$0.1431 & 0.1184 & 0.3108 & 0.4160 \\
\bottomrule
\end{tabularx}
\end{table}

\clearpage
\endgroup
\normalsize
\section{Training Seeds, Frame Order, and Video Overlap}
\label{app:checks}
\begingroup
\setlength{\intextsep}{5pt}
\small
\paragraph{Training set size.}
We reserve 2\% for validation and draw nested subsets of 1,646, 8,232, 16,464, 41,160, and 164,640 records, sampling replacement backgrounds from the corresponding subset. At 5\%, the default target normalization uses 18,997--19,043 records outside the subset; estimating statistics on the subset alone changes DINOv2-L mean $R^2$ by $+0.0023\pm0.0089$, leaving it $0.0026\pm0.0116$ below full-data V-JEPA~2 with OnlyAct.

\begin{table}[!ht]
\centering
\caption{\textbf{Action prediction by training seed.} Each entry averages $R^2$ over 12 datasets. The final column reports the mean and sample standard deviation. All rows use 10,000 updates.}
\label{tab:seeds}
\small
\renewcommand{\arraystretch}{1.14}
\setlength{\tabcolsep}{4pt}
\begin{tabularx}{\textwidth}{LC{42pt}*{3}{C{42pt}}C{87pt}}
\toprule
\rowcolor{TableHead}
\bfseries Encoder and method & \bfseries Data & \bfseries Seed 0 & \bfseries Seed 1 & \bfseries Seed 2 & \bfseries Mean $\pm$ SD \\
\midrule
DINOv2-L + OnlyAct & 100\% & 0.1703 & 0.1527 & 0.1309 & $0.1513\pm0.0197$ \\
\rowcolor{TableStripe}
DINOv2-L + Ours, forward motion & 100\% & 0.4838 & 0.4649 & 0.4634 & $0.4707\pm0.0114$ \\
\rowcolor{TableFocus}
\textbf{DINOv2-L + Ours} & 100\% & 0.5148 & 0.5098 & 0.5009 & $\mathbf{0.5085\pm0.0071}$ \\
\midrule
V-JEPA 2 + OnlyAct & 100\% & 0.4920 & 0.4845 & 0.4972 & $0.4912\pm0.0064$ \\
\rowcolor{TableFocus}
\textbf{V-JEPA 2 + Ours} & 100\% & 0.5490 & 0.5399 & 0.5364 & $\mathbf{0.5418\pm0.0065}$ \\
\midrule
DINOv2-L + Ours & 1\% & 0.4011 & 0.3810 & 0.3800 & $0.3874\pm0.0119$ \\
\rowcolor{TableStripe}
DINOv2-L + Ours & 5\% & 0.4875 & 0.4955 & 0.4760 & $0.4863\pm0.0098$ \\
DINOv2-L + Ours & 10\% & 0.4839 & 0.5018 & 0.4837 & $0.4898\pm0.0104$ \\
\rowcolor{TableStripe}
DINOv2-L + Ours & 25\% & 0.4982 & 0.5060 & 0.4971 & $0.5005\pm0.0049$ \\
\rowcolor{TableFocus}
DINOv2-L + Ours, subset normalization & 5\% & 0.4968 & 0.4878 & 0.4812 & $0.4886\pm0.0078$ \\
\bottomrule
\end{tabularx}
\end{table}

\paragraph{Frame order.}
We replace $a_{01}-a_{10}$ with $a_{01}$ or $a_{01}+a_{10}$, keeping $s=b_{01}$, Eq.~\eqref{eq:split_joint} and all losses fixed. The forward variant still runs the reverse pass without using its gradients. At seed~0, the forward and symmetric variants score 0.4838 and 0.2682 on DINOv2-L, and 0.5124 and 0.5090 on V-JEPA~2. Across three DINOv2-L runs, subtraction improves over forward features by $0.0319\pm0.0039$ on manipulation and $0.0555\pm0.0180$ on navigation.

On robosuite, MetaWorld, LIBERO, RE10K and ARKitScenes, we fit a ridge predictor to forward pairs, excluding gripper commands. Across three DINOv2-L runs, subtraction raises $R^2$ from 0.2332 to 0.4040 on reversed pairs and from 0.4623 to 0.5294 on two-step pairs. Figure~\ref{fig:phys} uses a different sample.

\paragraph{Training controls.}
In Table~\ref{tab:ablation}, we resumed the marked V-JEPA~2 run at step 3,000 and DINOv2-L runs in (a) and (b) at steps 1,000 and 8,000. We restored weights but reset optimizer moments and data order, so small differences warrant caution.

The first two rows of Table~\ref{tab:ablation}b use one branch without state matching. The second adds flow and depth prediction from $h$. The third retains both branches and state matching but still predicts from $h$. Clipping only optimized parameters gives 0.4867 for V-JEPA~2 with OnlyAct.

For DINOv2-L and V-JEPA~2, removing the depth head gives 0.5052 and 0.5376, and removing the flow head gives 0.4208 and 0.5313. Adding heads changes initialization and excludes the fixed projection from gradient clipping. To isolate motion supervision, we keep both heads and disable their losses. Disabling only the flow loss gives 0.4475 on DINOv2-L.

\paragraph{Video overlap.}
We remove 1,818 videos shared with any probe split, excluding 8,217 LIBERO, 2,215 DROID and 321 SpatialVID records. We reserve 3,144 for validation. Each run uses only its own training pool for backgrounds and normalization. The smaller pool matches the original 5\% subset and covers 5.34\% of the filtered pool.

\begin{table}[!ht]
\centering
\caption{\textbf{Retraining after removing shared videos.} We use seed~0 and keep all 12 continuous datasets for evaluation. Procgen uses macro-F1.}
\label{tab:filtered}
\small
\renewcommand{\arraystretch}{1.14}
\setlength{\tabcolsep}{4pt}
\begin{tabularx}{\textwidth}{LC{49pt}C{49pt}C{77pt}C{69pt}C{49pt}}
\toprule
\rowcolor{TableHead}
\bfseries Encoder and method & \bfseries Records & \bfseries All (12) & \bfseries Manipulation (9) & \bfseries Navigation (3) & \bfseries Procgen \\
\midrule
DINOv2-L + OnlyAct & 154,103 & 0.1262 & 0.1468 & 0.0644 & 0.1159 \\
\rowcolor{TableStripe}
DINOv2-L + Ours & 8,232 & 0.4882 & 0.4438 & 0.6214 & 0.2033 \\
\rowcolor{TableFocus}
\textbf{DINOv2-L + Ours} & 154,103 & \textbf{0.4995} & \textbf{0.4558} & \textbf{0.6306} & \textbf{0.2258} \\
\midrule
V-JEPA 2 + OnlyAct & 154,103 & 0.4746 & 0.4531 & 0.5388 & \textbf{0.1954} \\
\rowcolor{TableFocus}
\textbf{V-JEPA 2 + Ours} & 154,103 & \textbf{0.5364} & \textbf{0.4734} & \textbf{0.7253} & 0.1892 \\
\bottomrule
\end{tabularx}
\end{table}

\endgroup
\clearpage
\normalsize
\section{Encoder Size and Information in Each Branch}
\label{app:parts}
\small
\paragraph{Frozen encoders.}
For DINOv2-L, we concatenate $e_1-e_0$ and $(e_0+e_1)/2$, where $e_t$ is the mean patch feature of frame $t$. V-JEPA~2 encodes the pair jointly. We normalize the resulting 2,048 and 1,024 features to unit length. Both adapted encoders use 640 features.

\paragraph{Encoder size.}
We fix the projection width, learning rate, batch size, and update count across all six backbones.

\begin{table}[!ht]
\centering
\caption{\textbf{Action prediction across encoder sizes.} Each comparison uses seed~0 and 10,000 updates. Bold marks the higher $R^2$ in each pair. The last column counts datasets on which our method outperforms OnlyAct.}
\label{tab:backbones}
\small
\setlength{\tabcolsep}{4pt}
\renewcommand{\arraystretch}{1.15}
\begin{tabularx}{\textwidth}{L*{6}{C{46pt}}C{38pt}}
\toprule
\rowcolor{TableHead}
 & \multicolumn{2}{c}{\bfseries All (12)} & \multicolumn{2}{c}{\bfseries Manipulation (9)} & \multicolumn{2}{c}{\bfseries Navigation (3)} & \\
\cmidrule(lr){2-3}\cmidrule(lr){4-5}\cmidrule(lr){6-7}
\rowcolor{TableHead}
\bfseries Encoder & \bfseries OnlyAct & \bfseries Ours & \bfseries OnlyAct & \bfseries Ours & \bfseries OnlyAct & \bfseries Ours & \bfseries Wins \\
\midrule
DINOv2-S & 0.1799 & \textbf{0.4798} & 0.2184 & \textbf{0.4370} & 0.0646 & \textbf{0.6085} & 12/12 \\
\rowcolor{TableStripe}
DINOv2-B & 0.1459 & \textbf{0.4908} & 0.1947 & \textbf{0.4436} & $-$0.0005 & \textbf{0.6325} & 12/12 \\
DINOv2-L & 0.1703 & \textbf{0.5148} & 0.1988 & \textbf{0.4708} & 0.0847 & \textbf{0.6469} & 12/12 \\
\rowcolor{TableStripe}
DINOv2-g & 0.1205 & \textbf{0.5162} & 0.1438 & \textbf{0.4674} & 0.0506 & \textbf{0.6627} & 12/12 \\
\midrule
V-JEPA 2-L & 0.4920 & \textbf{0.5490} & 0.4606 & \textbf{0.4867} & 0.5860 & \textbf{0.7361} & 12/12 \\
V-JEPA 2-g & 0.4762 & \textbf{0.5464} & 0.4430 & \textbf{0.4835} & 0.5758 & \textbf{0.7350} & 12/12 \\
\bottomrule
\end{tabularx}
\end{table}

All six encoders improve over OnlyAct on all 12 datasets at seed~0, with mean $R^2$ gains ranging from 0.300 to 0.396 for DINOv2, while V-JEPA~2-L and V-JEPA~2-g reach 0.5490 and 0.5464. On V-JEPA~2-H, mean $R^2$ rises from 0.4696 to 0.5382, with gains on 9 of 12 datasets.

\paragraph{Arm translation and gripper labels.}
For each of three training seeds, we freeze the encoder and fit ridge regressions to the first 384 coordinates of $h$, the last 256 or all 640. We pool the three translation coordinates for $R^2$. LIBERO records a gripper command ($-1$ or $+1$). RLBench records whether the gripper is open at the first frame (0 or 1).

We sample 300 evenly spaced demonstrations per dataset. Testing on unseen demonstrations within scenes (seed 42) gives 2,400 test transitions from 60 LIBERO demonstrations and 2,160 from 54 RLBench demonstrations. We reserve one sixth of the training demonstrations for validation, standardize features on the fitting split and select a ridge penalty from $10^{-4},10^{-3},\ldots,10^1$ per input and target. We refit on all training demonstrations.

\paragraph{Unseen-task evaluation.}
We divide 49 LIBERO tasks and 18 RLBench tasks into five folds per dataset, balancing demonstration counts. We test on each fold in turn, tune the penalty on the next fold using the other three for fitting, then refit on all four training folds. We pool 12,000 predictions per dataset for $R^2$. These folds apply only to the predictors.

\begin{table}[!ht]
\centering
\caption{\textbf{Feature count and normalization.} We hold out demonstrations (Demo) or tasks (Task) and report mean $R^2$ over three training seeds. The first three columns per target use 256 coordinates. The last two use each branch normalized separately.}
\label{tab:branch_checks}
\small
\setlength{\tabcolsep}{1.8pt}
\renewcommand{\arraystretch}{1.08}
\begin{tabular*}{\textwidth}{@{\extracolsep{\fill}}lll*{10}{c}@{}}
\toprule
 & & & \multicolumn{5}{c}{\textit{Arm translation}} & \multicolumn{5}{c}{\textit{Gripper label}} \\
\cmidrule(lr){4-8}\cmidrule(lr){9-13}
\textbf{Dataset} & \textbf{Encoder} & \textbf{Split} & $v_{256}$ & State & Mix & $\hat v$ & $\hat s$ & $v_{256}$ & State & Mix & $\hat v$ & $\hat s$ \\
\midrule
LIBERO & DINOv2-L & Demo & 0.671 & 0.671 & \textbf{0.703} & 0.691 & 0.678 & 0.381 & \textbf{0.510} & 0.481 & 0.405 & 0.523 \\
 &  & Task & 0.589 & 0.600 & \textbf{0.632} & 0.603 & 0.609 & 0.229 & \textbf{0.424} & 0.342 & 0.221 & 0.434 \\
 & V-JEPA~2 & Demo & 0.763 & 0.752 & \textbf{0.778} & 0.773 & 0.757 & 0.373 & \textbf{0.512} & 0.473 & 0.404 & 0.525 \\
 &  & Task & 0.716 & 0.700 & \textbf{0.733} & 0.723 & 0.706 & 0.245 & \textbf{0.369} & 0.342 & 0.268 & 0.385 \\
\midrule
RLBench & DINOv2-L & Demo & \textbf{0.666} & 0.584 & 0.657 & 0.680 & 0.582 & 0.385 & 0.467 & \textbf{0.479} & 0.407 & 0.485 \\
 &  & Task & \textbf{0.603} & 0.514 & 0.593 & 0.617 & 0.516 & 0.213 & \textbf{0.323} & 0.313 & 0.232 & 0.333 \\
 & V-JEPA~2 & Demo & \textbf{0.736} & 0.714 & 0.733 & 0.744 & 0.700 & 0.387 & \textbf{0.516} & 0.493 & 0.408 & 0.510 \\
 &  & Task & \textbf{0.682} & 0.639 & 0.664 & 0.687 & 0.630 & 0.211 & \textbf{0.351} & 0.292 & 0.211 & 0.357 \\
\bottomrule
\end{tabular*}
\end{table}

\paragraph{Equal feature counts.}
We compare state with 256 coordinates drawn from motion ($v_{256}$) or the full action (Mix), averaging five draws shared across splits and seeds. We also normalize each full branch separately. On held-out RLBench tasks, motion predicts translation best at equal width. On LIBERO, mixed features work best for translation. State predicts the gripper label best at equal width on both datasets when we hold out tasks.

\clearpage
\normalsize
\subsection{Exchanging Motion and State Between Demonstrations}
\label{app:swap}
\small
We take one transition from each of two demonstrations $A$ and $B$ of the same task. We exchange state before normalization,
\begin{equation}
h_{AB}=\frac{[2v_A,s_B]}{\sqrt{4\lVert v_A\rVert^2+\lVert s_B\rVert^2}},
\qquad
h_{BA}=\frac{[2v_B,s_A]}{\sqrt{4\lVert v_B\rVert^2+\lVert s_A\rVert^2}}.
\label{eq:swap}
\end{equation}
We fit the full predictor in Table~\ref{tab:parts} on intact actions from other tasks. For $AB$, the predicted translation should have higher cosine similarity with $A$ than with $B$. We reverse this assignment for $BA$ and score intact actions against their own sources. Ties count as errors.

\paragraph{Pair selection.}
We exclude the first and last transitions and those at or below the lower quartile of translation length in each dataset. Gripper labels must match both neighbors. Within each task, we pair transitions from different demonstrations without replacement in a fixed random order. Requiring different labels and an angle above $120^\circ$ between translations gives 2,535 pairs from 41 LIBERO tasks and 1,990 from 17 RLBench tasks. Models, seeds and partitions share pairs.

\begin{table}[!ht]
\centering
\caption{\textbf{Arm direction accuracy (\%) after swapping motion and state between demonstrations.} We compare intact actions, random splits matched in dimension (Width) or in both dimension and norm (Norm), and learned branches (Swap). We show the sample standard deviation across three training seeds for Swap.}
\label{tab:swap}
\small
\setlength{\tabcolsep}{6pt}
\renewcommand{\arraystretch}{1.10}
\begin{tabular*}{\textwidth}{@{\extracolsep{\fill}}llcccc@{}}
\toprule
\textbf{Dataset} & \textbf{Encoder} & \textbf{Intact} & \textbf{Width} & \textbf{Norm} & \textbf{Swap}\\
\midrule
LIBERO & DINOv2-L & 98.5 & 65.3 & 81.6 & $87.5\,\pm\,4.5$ \\
 & V-JEPA~2 & 99.3 & 61.5 & 74.1 & $95.0\,\pm\,2.1$ \\
\midrule
RLBench & DINOv2-L & 93.8 & 62.1 & 72.3 & $85.2\,\pm\,1.6$ \\
 & V-JEPA~2 & 94.9 & 61.6 & 67.6 & $80.7\,\pm\,0.6$ \\
\bottomrule
\end{tabular*}
\end{table}

\paragraph{Random splits.}
We take 384 random coordinates from $[2v_A,s_A]$ and the remaining 256 from $[2v_B,s_B]$, keeping positions fixed. For the stricter control in Table~\ref{tab:parts}, we also rescale the two blocks to lengths $2\|v_A\|$ and $\|s_B\|$ before joint normalization. We average over the same 32 splits in both directions.

\paragraph{Changing one branch at a time.}
We change motion by comparing $AA$ with $BA$ and $BB$ with $AB$. We change state by comparing $AA$ with $AB$ and $BB$ with $BA$. We fix the other branch before normalization. Figure~\ref{fig:swap_changes} counts how often the predictor switches between the two candidate directions, regardless of correctness.

\paragraph{Variation across tasks and seeds.}
On the original pairs, direction accuracy exceeds the mean of the rescaled splits for both encoders, both datasets and all three seeds. On LIBERO the gains in percentage points are $5.9$ $[3.7,8.0]$ for DINOv2-L and $20.9$ $[18.7,22.9]$ for V-JEPA~2. On RLBench they are $12.9$ $[9.7,17.0]$ and $13.1$ $[9.2,17.9]$, respectively. We resample tasks 10,000 times for 95\% percentile intervals, keeping all pairs, directions and seeds together within tasks. Models and splits stay fixed.

\begin{table}[!ht]
\centering
\caption{\textbf{Arm direction accuracy (\%) with matching gripper labels.} We compare learned branch swaps against 32 random splits matched in dimension and norm on pairs with opposite arm directions and identical gripper labels. Differences are in percentage points.}
\label{tab:swap_controls}
\small
\setlength{\tabcolsep}{6pt}
\renewcommand{\arraystretch}{1.10}
\begin{tabular*}{\textwidth}{@{\extracolsep{\fill}}llcccc@{}}
\toprule
\textbf{Dataset} & \textbf{Encoder} & \textbf{Pairs} & \textbf{Random} & \textbf{Swap} & \textbf{Difference [95\% CI]}\\
\midrule
LIBERO & DINOv2-L & 1,746 & 77.5 & 80.8 & $+3.3\ [ 0.4,\,6.0]$ \\
 & V-JEPA~2 &  & 70.1 & 87.8 & $+17.7\ [ 14.6,\,20.5]$ \\
\midrule
RLBench & DINOv2-L & 1,458 & 74.7 & 87.5 & $+12.8\ [ 10.3,\,15.7]$ \\
 & V-JEPA~2 &  & 69.8 & 83.9 & $+14.1\ [ 9.4,\,19.6]$ \\
\bottomrule
\end{tabular*}
\end{table}

\paragraph{Controlling for the gripper label.}
For Figure~\ref{fig:swap_changes}b and Table~\ref{tab:swap_controls}, we keep the angle above $120^\circ$ and require matching gripper labels. With matching labels, both encoders consistently outperform the average random split matched in dimension and norm.

\clearpage
\normalsize
\subsection{Motion in the First Generated Frame}
\label{app:swap_video}
\small
We use the frozen AdaWorld generators from Table~\ref{tab:encoder_transfer} with the seed~0 encoders. For each pair, we take six frames from a third demonstration of the same task. All three demonstrations lie outside the generator training pool. We fix the history and diffusion noise across intact actions, branch swaps and two random splits per task matched in size and norm. Both encoders use the same splits.

\begin{figure}[!ht]
    \centering
    \includegraphics[width=0.84\textwidth]{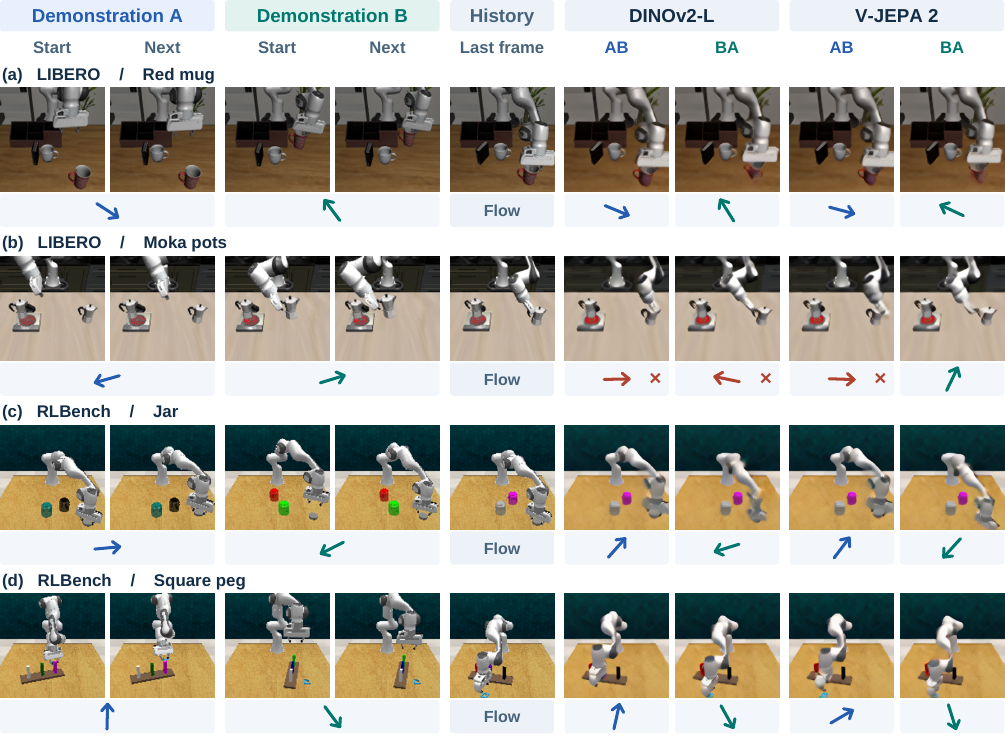}
    \caption{\textbf{The first frame after a branch swap.} In $AB$, motion comes from $A$ and state from $B$. In $BA$, the sources switch. Arrows show flow direction and red crosses mark direction errors.}
    \label{fig:swap_frames}
\end{figure}

\paragraph{Selecting and scoring transitions.}
We keep pairs from Table~\ref{tab:swap} whose image motions also disagree. Both flow vectors must exceed 0.2 pixels and their dot product must be negative (Appendix~\ref{app:flow}). We take the first eligible pair per task in a fixed random order, giving 16 LIBERO and 17 RLBench tasks. To avoid accumulated error, we generate one frame. Its flow must exceed 0.2 pixels and point closer to the motion source than to the other recording.

\begin{table}[!ht]
\centering
\caption{\textbf{Direction of the first generated movement.} We count correct predictions and histories with two correct predictions. Each task has two random splits. $\Delta$ gives Swap minus Random in percentage points with a 95\% interval from resampling tasks.}
\label{tab:swap_video}
\small
\setlength{\tabcolsep}{2.2pt}
\renewcommand{\arraystretch}{1.08}
\begin{tabular*}{\textwidth}{@{\extracolsep{\fill}}ll*{2}{cccc}@{}}
\toprule
 & & \multicolumn{4}{c}{\textit{Per direction}} & \multicolumn{4}{c}{\textit{Both directions}} \\
\cmidrule(lr){3-6}\cmidrule(lr){7-10}
\textbf{Dataset} & \textbf{Encoder} & Intact & Random & Swap & $\Delta$ [95\% CI] & Intact & Random & Swap & $\Delta$ [95\% CI] \\
\midrule
LIBERO & DINOv2-L & 30/32 & 55/64 & 29/32 & $+4.7\ [ -1.6,\,12.5]$ & 15/16 & 24/32 & 14/16 & $+12.5\ [ 0.0,\,28.1]$ \\
 & V-JEPA~2 & 31/32 & 58/64 & 30/32 & $+3.1\ [ -3.1,\,9.4]$ & 15/16 & 26/32 & 14/16 & $+6.2\ [ -6.2,\,18.8]$ \\
\midrule
RLBench & DINOv2-L & 34/34 & 57/68 & 32/34 & $+10.3\ [ 2.9,\,20.6]$ & 17/17 & 23/34 & 15/17 & $+20.6\ [ 5.9,\,41.2]$ \\
 & V-JEPA~2 & 33/34 & 53/68 & 31/34 & $+13.2\ [ 0.0,\,26.5]$ & 16/17 & 20/34 & 14/17 & $+23.5\ [ 0.0,\,47.1]$ \\
\midrule
\textbf{Pooled} & DINOv2-L & 64/66 & 112/132 & \textbf{61/66} & $+7.6\ [ 2.3,\,14.4]$ & 32/33 & 47/66 & \textbf{29/33} & $+16.7\ [ 6.1,\,28.8]$ \\
 & V-JEPA~2 & 64/66 & 111/132 & \textbf{61/66} & $+8.3\ [ 1.5,\,15.9]$ & 31/33 & 46/66 & \textbf{28/33} & $+15.2\ [ 1.5,\,28.8]$ \\
\bottomrule
\end{tabular*}
\end{table}

For pooled intervals we resample tasks within each dataset, keeping both directions and both random splits together. Across the 33 tasks, learned branch swaps outperform dimension- and norm-matched random splits on both encoders, with larger gains on RLBench.

\clearpage
\normalsize
\section{Video Generation, Motion Transfer, and Frame Reversal}
\label{app:rollouts}
\label{app:flow}
\label{app:paired}
\small
\paragraph{Generation and optical flow.}
We train three AdaWorld generators on 19,946 clips for 20,000 updates with frozen seed~0 encoders and use the published V-JEPA~2 checkpoint for OnlyAct~\citep{onlyact2026}. All generators share test inputs and diffusion noise. From six context frames we predict 19 frames at $256\times256$ with 25 diffusion steps, guidance scale 1.1 and seed~32. During replay, each video supplies its own actions; during transfer, actions come from another scene.

We pair opposing motions on LIBERO (40 pairs), RLBench (40 pairs) and SpatialVID (20 pairs), and different driving logs on nuScenes (28 dev and 12 conf pairs). Some pairs share a source. From the last context frame onward, we estimate Farneb{\"a}ck flow at $128\times128$ between successive frames and average over pixels moving more than 0.3 pixels, returning zero if fewer than 1\% qualify. We average cosine similarity over steps where both vectors exceed 0.2 pixels and require at least three such steps per pair. When motions conflict (negative dot product between recorded flows), a prediction counts as correct if its flow exceeds 0.2 pixels and points closer in cosine to the source than to the target.

\begin{table}[!ht]
\centering
\caption{\textbf{Replaying and transferring actions.} PSNR uses all replay clips. Cosine uses $N$ pairs shared within each encoder. We average splits equally for both. The last columns pool steps with opposing motions.}
\label{tab:transfer_pairs}
\small
\setlength{\tabcolsep}{3pt}
\renewcommand{\arraystretch}{1.0}
\begin{tabularx}{\textwidth}{C{51pt}LC{23pt}*{6}{C{43pt}}}
\toprule
\rowcolor{TableHead}
 & & & \multicolumn{2}{c}{\bfseries Replay PSNR (dB)} & \multicolumn{2}{c}{\bfseries Transfer cosine} & \multicolumn{2}{c}{\bfseries Follows source (\%)} \\
\cmidrule(lr){4-5}\cmidrule(lr){6-7}\cmidrule(lr){8-9}
\rowcolor{TableHead}
\bfseries Encoder & \bfseries Split & $N$ & \bfseries OnlyAct & \bfseries Ours & \bfseries OnlyAct & \bfseries Ours & \bfseries OnlyAct & \bfseries Ours \\
\midrule
DINOv2-L & LIBERO & 40 & 19.07 & \textbf{20.05} & 0.371 & \textbf{0.904} & 51.2 & \textbf{95.4} \\
\rowcolor{TableStripe}
 & RLBench & 39 & 17.70 & \textbf{17.97} & $-$0.049 & \textbf{0.660} & 38.0 & \textbf{75.1} \\
 & SpatialVID & 20 & 15.50 & \textbf{16.55} & $-$0.221 & \textbf{0.708} & 16.2 & \textbf{78.6} \\
\rowcolor{TableStripe}
 & nuScenes dev & 21 & 18.04 & \textbf{19.07} & $-$0.038 & \textbf{0.743} & 19.8 & \textbf{82.9} \\
 & nuScenes conf & 12 & 19.50 & \textbf{19.63} & 0.438 & \textbf{0.623} & 14.8 & \textbf{55.6} \\
\cmidrule(lr){2-9}
\rowcolor{TableFocus}
 & Overall & 132 & 17.96 & \textbf{18.65} & 0.100 & \textbf{0.728} & 32.9 & \textbf{82.4} \\
\midrule
V-JEPA 2 & LIBERO & 40 & 20.33 & \textbf{20.72} & 0.921 & \textbf{0.924} & \textbf{96.0} & 95.0 \\
\rowcolor{TableStripe}
 & RLBench & 40 & \textbf{18.57} & 18.33 & 0.678 & \textbf{0.703} & 75.1 & \textbf{83.3} \\
 & SpatialVID & 20 & 16.10 & \textbf{16.77} & 0.608 & \textbf{0.750} & 75.2 & \textbf{83.8} \\
\rowcolor{TableStripe}
 & nuScenes dev & 23 & 18.55 & \textbf{19.19} & 0.699 & \textbf{0.700} & \textbf{82.0} & 81.1 \\
 & nuScenes conf & 12 & 19.39 & \textbf{19.91} & 0.619 & \textbf{0.799} & 29.6 & \textbf{70.4} \\
\cmidrule(lr){2-9}
\rowcolor{TableFocus}
 & Overall & 135 & 18.59 & \textbf{18.98} & 0.705 & \textbf{0.775} & 81.0 & \textbf{85.8} \\
\bottomrule
\end{tabularx}
\end{table}

\paragraph{Transfer summary.}
Across all 140 pairs including driving, our method improves mean transfer cosine by 0.628 on 132 shared pairs for DINOv2-L and 0.070 on 135 shared pairs for V-JEPA~2 (95\% bootstrap intervals $[0.543,0.725]$ and $[0.033,0.110]$ across 20,000 resamples of target scenes within splits). Across the 879 conflicting steps on LIBERO, RLBench and SpatialVID (Table~\ref{tab:encoder_transfer}), DINOv2-L gains 46.3 percentage points ($[39.3,53.0]$) and V-JEPA~2 gains 5.1 points ($[1.6,8.6]$), narrowing the encoder gap by 41.2 points ($[33.9,48.4]$).

\begin{figure}[!ht]
    \centering
    \includegraphics[width=0.94\textwidth]{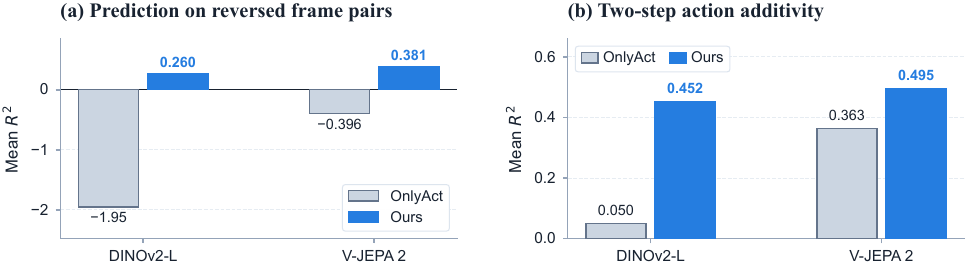}
    \caption{\textbf{Frame reversal and two-step additivity.} We fit a linear predictor on forward pairs across five datasets and evaluate it on (a) reversed pairs with negated motion labels and (b) two-step pairs using the sum of consecutive latent actions.}
    \label{fig:phys}
\end{figure}

\paragraph{Frame reversal and two-step additivity.}
We fit linear predictors on forward pairs and evaluate them on reversed test pairs (negating motion labels and excluding gripper commands) and on two-step pairs using the sum of consecutive actions. On reversed pairs, mean $R^2$ rises from $-1.952$ to 0.260 for DINOv2-L and from $-0.396$ to 0.381 for V-JEPA~2; on two-step pairs, it rises from 0.050 to 0.452 and from 0.363 to 0.495, respectively (Figure~\ref{fig:phys}).

\clearpage
\normalsize
\section{Command Following}
\label{app:commands}
\small
\paragraph{Mapping commands to actions.}
At step zero, we take the action from the final transition of each labeled clip, apply the generator's input transform and average the results over 100 clips per discrete command. For nuScenes, we map forward and lateral displacement to action features with a two-layer network trained on 100 clips for 3,000 steps. The generator weights stay fixed at this stage. All four models use the same labeled examples.

\begin{table}[!ht]
\centering
\caption{\textbf{Command following at step 0.} Both methods use the same labeled examples to fit the mapping for each encoder. The generator stays fixed. Bold marks the higher score in each pair.}
\label{tab:initial}
\small
\setlength{\tabcolsep}{3pt}
\renewcommand{\arraystretch}{1.05}
\begin{tabularx}{\textwidth}{LC{66pt}*{6}{C{49pt}}}
\toprule
\rowcolor{TableHead}
 & & \multicolumn{2}{c}{\bfseries PSNR (dB)} & \multicolumn{2}{c}{\bfseries Follow} & \multicolumn{2}{c}{\bfseries Control (dB)} \\
\cmidrule(lr){3-4}\cmidrule(lr){5-6}\cmidrule(lr){7-8}
\rowcolor{TableHead}
\bfseries Domain & \bfseries Encoder & \bfseries OnlyAct & \bfseries Ours & \bfseries OnlyAct & \bfseries Ours & \bfseries OnlyAct & \bfseries Ours \\
\midrule
DMLab & DINOv2-L & 18.37 & \textbf{19.58} & 0.344 & \textbf{0.818} & 0.07 & \textbf{4.45} \\
\rowcolor{TableStripe}
 & V-JEPA 2 & 19.28 & \textbf{19.79} & 0.591 & \textbf{0.850} & 2.62 & \textbf{5.03} \\
\midrule
Habitat & DINOv2-L & 18.68 & \textbf{19.68} & 0.350 & \textbf{0.598} & 0.15 & \textbf{2.91} \\
\rowcolor{TableStripe}
 & V-JEPA 2 & \textbf{20.56} & 20.13 & \textbf{0.670} & 0.669 & \textbf{3.49} & 3.44 \\
\midrule
Minecraft & DINOv2-L & \textbf{22.91} & 22.12 & 0.416 & \textbf{0.788} & 1.22 & \textbf{6.58} \\
\rowcolor{TableStripe}
 & V-JEPA 2 & \textbf{22.57} & 22.10 & 0.784 & \textbf{0.807} & 5.07 & \textbf{6.52} \\
\midrule
nuScenes & DINOv2-L & \textbf{24.59} & 24.42 & 0.595 & \textbf{0.938} & 0.02 & \textbf{0.21} \\
\rowcolor{TableStripe}
 & V-JEPA 2 & \textbf{24.59} & 24.27 & 0.750 & \textbf{0.952} & 0.08 & \textbf{0.34} \\
\bottomrule
\end{tabularx}
\end{table}

\paragraph{Evaluation.}
Given six frames, we predict one frame per command using the same noise, five sampling steps and guidance scale 1.05. In discrete domains, we try three commands in each of 300 contexts. Follow measures how often an inverse model trained on real videos recovers the requested command. On real transitions, it scores 0.997 on DMLab, 0.787 on Habitat and 0.900 on Minecraft. On nuScenes we average Spearman correlation between requested and predicted forward displacement over 60 examples, each with five commands. Control measures the PSNR for the recorded command minus the mean for the alternatives.

\begin{table}[!ht]
\centering
\caption{\textbf{Individual commands at step 0.} We report the fraction of 300 predictions per command that the inverse model classifies correctly. All three Minecraft commands include a jump.}
\label{tab:commands}
\small
\setlength{\tabcolsep}{4pt}
\renewcommand{\arraystretch}{1.05}
\begin{tabularx}{\textwidth}{C{64pt}L*{4}{C{56pt}}}
\toprule
\rowcolor{TableHead}
\bfseries Domain & \bfseries Encoder and method & \bfseries Left & \bfseries Right & \bfseries Forward & \bfseries Mean \\
\midrule
DMLab & DINOv2-L + OnlyAct & 0.287 & 0.220 & 0.527 & 0.344 \\
\rowcolor{TableStripe}
 & DINOv2-L + Ours & 0.833 & 0.943 & 0.677 & 0.818 \\
 & V-JEPA 2 + OnlyAct & 0.500 & 0.607 & 0.667 & 0.591 \\
\rowcolor{TableStripe}
 & V-JEPA 2 + Ours & 0.913 & 0.953 & 0.683 & 0.850 \\
\midrule
Habitat & DINOv2-L + OnlyAct & 0.470 & 0.290 & 0.290 & 0.350 \\
\rowcolor{TableStripe}
 & DINOv2-L + Ours & 0.720 & 0.600 & 0.473 & 0.598 \\
 & V-JEPA 2 + OnlyAct & 0.917 & 0.707 & 0.387 & 0.670 \\
\rowcolor{TableStripe}
 & V-JEPA 2 + Ours & 0.837 & 0.693 & 0.477 & 0.669 \\
\midrule
Minecraft & DINOv2-L + OnlyAct & 0.033 & 0.317 & 0.897 & 0.416 \\
\rowcolor{TableStripe}
 & DINOv2-L + Ours & 0.650 & 0.723 & 0.990 & 0.788 \\
 & V-JEPA 2 + OnlyAct & 0.507 & 0.853 & 0.993 & 0.784 \\
\rowcolor{TableStripe}
 & V-JEPA 2 + Ours & 0.603 & 0.823 & 0.993 & 0.807 \\
\bottomrule
\end{tabularx}
\end{table}

\paragraph{Turns and forward movement.}
On DMLab, DINOv2-L gains 381 correct turns and 45 correct forward moves over OnlyAct at initialization (Table~\ref{tab:commands}). V-JEPA~2 gains 228 and 5, respectively. On Habitat, our V-JEPA~2 gets 28 fewer turns right and 27 more forward moves right. On Minecraft, both V-JEPA~2 models get 298 of 300 forward moves right. Our model gains 29 correct left turns and loses 9 right turns.

\paragraph{Average accuracy.}
Each discrete domain contributes 900 predictions to Table~\ref{tab:follow}. Relative to OnlyAct, our V-JEPA~2 gains 233 correct predictions on DMLab and 20 on Minecraft and loses one on Habitat at step~0. After updating the mapping alone (Table~\ref{tab:frozen}), it gains 9 on Minecraft and 11 on Habitat and loses 2 on DMLab. We compute differences before rounding.

\paragraph{Image quality and command following.}
On Minecraft, our DINOv2-L improves Follow from 0.416 to 0.788 while PSNR falls by 0.79~dB. The recorded command's PSNR advantage over the alternatives grows from 1.22 to 6.58~dB. The generated frames respond more distinctly to commands even as they match the recorded pixels less closely.

\clearpage
\normalsize
\section{Adapting to Labeled Commands}
\label{app:updates}
\small
We use AdamW for 800 updates (seed 32, batch size 32, 100 warmup steps). The mapping learning rate is $0.00242$ with standardized inputs on DMLab and Minecraft, and $5\times10^{-5}$ with original inputs elsewhere. Joint updates use $5\times10^{-6}$ for the generator U-Net.

\subsection{Joint Updates}
We compare methods on V-JEPA~2 in Table~\ref{tab:t3} and encoders with our method in Table~\ref{tab:adapt}.

\begin{table}[!ht]
\centering
\caption{\textbf{Joint updates with V-JEPA~2.} We evaluate OnlyAct at 0 and 200 updates and use published scores at 800~\citep{onlyact2026}. Follow measures accuracy or rank correlation on nuScenes. Control measures the PSNR gain over alternatives.}
\label{tab:t3}
\small
\setlength{\tabcolsep}{4pt}
\begin{tabularx}{\textwidth}{LR{47pt}*{6}{C{51pt}}}
\toprule
\rowcolor{TableHead}
 &  & \multicolumn{2}{c}{\bfseries PSNR (dB)} & \multicolumn{2}{c}{\bfseries Follow} & \multicolumn{2}{c}{\bfseries Control (dB)} \\
\cmidrule(lr){3-4}\cmidrule(lr){5-6}\cmidrule(lr){7-8}
\rowcolor{TableHead}
\bfseries Domain & \bfseries Updates & \bfseries OnlyAct & \bfseries Ours & \bfseries OnlyAct & \bfseries Ours & \bfseries OnlyAct & \bfseries Ours \\
\midrule
\rowcolor{TableStripe}
 & 0 & 19.28 & \textbf{19.79} & 0.591 & \textbf{0.850} & 2.62 & \textbf{5.03} \\
 & 200 & 22.81 & \textbf{22.87} & \textbf{0.897} & 0.884 & 8.55 & \textbf{8.66} \\
\rowcolor{TableFocus}
\multirow{-3}{*}{DMLab} & 800 & \textbf{23.11} & 22.90 & \textbf{0.901} & 0.890 & \textbf{8.95} & 8.84 \\
\midrule
\rowcolor{TableStripe}
 & 0 & \textbf{20.56} & 20.13 & \textbf{0.670} & 0.669 & \textbf{3.49} & 3.44 \\
 & 200 & 23.28 & \textbf{23.37} & 0.743 & \textbf{0.749} & 6.79 & \textbf{6.81} \\
\rowcolor{TableFocus}
\multirow{-3}{*}{Habitat} & 800 & 23.74 & \textbf{23.76} & \textbf{0.767} & 0.759 & \textbf{7.35} & \textbf{7.35} \\
\midrule
\rowcolor{TableStripe}
 & 0 & \textbf{22.57} & 22.10 & 0.784 & \textbf{0.807} & 5.07 & \textbf{6.52} \\
 & 200 & \textbf{23.57} & 23.49 & 0.820 & \textbf{0.824} & \textbf{7.65} & 7.59 \\
\rowcolor{TableFocus}
\multirow{-3}{*}{Minecraft} & 800 & 23.54 & \textbf{23.61} & \textbf{0.821} & 0.808 & 7.81 & \textbf{7.90} \\
\midrule
\rowcolor{TableStripe}
 & 0 & \textbf{24.59} & 24.27 & 0.750 & \textbf{0.952} & 0.08 & \textbf{0.34} \\
 & 200 & \textbf{24.84} & 24.83 & \textbf{0.873} & 0.780 & 0.26 & \textbf{0.30} \\
\rowcolor{TableFocus}
\multirow{-3}{*}{nuScenes} & 800 & \textbf{24.76} & 24.72 & 0.928 & \textbf{0.955} & \textbf{0.64} & 0.63 \\
\bottomrule
\end{tabularx}
\end{table}

\begin{table}[!ht]
\centering
\caption{\textbf{Joint updates with our method.} Bold marks the higher score for each metric at each step.}
\label{tab:adapt}
\small
\setlength{\tabcolsep}{4pt}
\renewcommand{\arraystretch}{1.04}
\begin{tabularx}{\textwidth}{LC{46pt}*{6}{C{50pt}}}
\toprule
\rowcolor{TableHead}
 & & \multicolumn{2}{c}{\bfseries PSNR (dB)} & \multicolumn{2}{c}{\bfseries Follow} & \multicolumn{2}{c}{\bfseries Control (dB)} \\
\cmidrule(lr){3-4}\cmidrule(lr){5-6}\cmidrule(lr){7-8}
\rowcolor{TableHead}
\bfseries Domain & \bfseries Updates & \bfseries DINOv2-L & \bfseries V-JEPA 2 & \bfseries DINOv2-L & \bfseries V-JEPA 2 & \bfseries DINOv2-L & \bfseries V-JEPA 2 \\
\midrule
DMLab & 0 & 19.58 & \textbf{19.79} & 0.818 & \textbf{0.850} & 4.45 & \textbf{5.03} \\
\rowcolor{TableStripe}
 & 200 & 22.65 & \textbf{22.87} & \textbf{0.892} & 0.884 & 8.49 & \textbf{8.66} \\
 & 800 & \textbf{22.92} & 22.90 & 0.889 & \textbf{0.890} & \textbf{8.86} & 8.84 \\
\midrule
Habitat & 0 & 19.68 & \textbf{20.13} & 0.598 & \textbf{0.669} & 2.91 & \textbf{3.44} \\
\rowcolor{TableStripe}
 & 200 & 23.10 & \textbf{23.37} & 0.741 & \textbf{0.749} & 6.62 & \textbf{6.81} \\
 & 800 & 23.73 & \textbf{23.76} & 0.753 & \textbf{0.759} & \textbf{7.35} & \textbf{7.35} \\
\midrule
Minecraft & 0 & \textbf{22.12} & 22.10 & 0.788 & \textbf{0.807} & \textbf{6.58} & 6.52 \\
\rowcolor{TableStripe}
 & 200 & \textbf{23.49} & \textbf{23.49} & 0.820 & \textbf{0.824} & \textbf{7.60} & 7.59 \\
 & 800 & 23.59 & \textbf{23.61} & \textbf{0.811} & 0.808 & \textbf{7.92} & 7.90 \\
\midrule
nuScenes & 0 & \textbf{24.42} & 24.27 & 0.938 & \textbf{0.952} & 0.21 & \textbf{0.34} \\
\rowcolor{TableStripe}
 & 200 & \textbf{24.83} & \textbf{24.83} & \textbf{0.907} & 0.780 & \textbf{0.36} & 0.30 \\
 & 800 & \textbf{24.75} & 24.72 & 0.927 & \textbf{0.955} & \textbf{0.71} & 0.63 \\
\bottomrule
\end{tabularx}
\end{table}

\paragraph{Comparing encoders.}
On nuScenes, DINOv2-L leads at step 200 and V-JEPA~2 at step 800. Across domains, the two encoders finish within 0.04~dB of each other in PSNR.

\clearpage
\subsection{Updating Only the Command Mapping}
\label{app:fixed}
We use the initial mapping from Table~\ref{tab:initial} and keep the generator fixed. Where we also run joint updates, both settings use the same examples in the same order. Only the command embeddings or the nuScenes network change here.

\begin{table}[!ht]
\centering
\caption{\textbf{Updating only the command mapping.} Each row starts from the corresponding mapping in Table~\ref{tab:initial}. We freeze the generator and optimize 1,920 parameters for discrete commands or 412,160 for nuScenes. PSNR and Control are in dB.}
\label{tab:frozen}
\small
\setlength{\tabcolsep}{3pt}
\renewcommand{\arraystretch}{0.96}
\begin{tabularx}{\textwidth}{C{55pt}L*{6}{C{43pt}}}
\toprule
\rowcolor{TableHead}
 & & \multicolumn{3}{c}{\bfseries 200 updates} & \multicolumn{3}{c}{\bfseries 800 updates} \\
\cmidrule(lr){3-5}\cmidrule(lr){6-8}
\rowcolor{TableHead}
\bfseries Domain & \bfseries Encoder and method & \bfseries PSNR & \bfseries Follow & \bfseries Control & \bfseries PSNR & \bfseries Follow & \bfseries Control \\
\midrule
DMLab & DINOv2-L + OnlyAct & 18.86 & 0.367 & 0.48 & 19.46 & 0.507 & 2.11 \\
\rowcolor{TableStripe}
 & DINOv2-L + Ours & 20.63 & 0.863 & 5.63 & 20.86 & 0.866 & 6.16 \\
 & V-JEPA 2 + OnlyAct & 20.48 & 0.834 & 5.26 & 20.78 & 0.873 & 5.99 \\
\rowcolor{TableStripe}
 & V-JEPA 2 + Ours & 20.75 & 0.872 & 5.91 & 20.94 & 0.871 & 6.25 \\
\midrule
Habitat & DINOv2-L + OnlyAct & 18.68 & 0.349 & 0.16 & 18.70 & 0.347 & 0.19 \\
\rowcolor{TableStripe}
 & DINOv2-L + Ours & 19.75 & 0.612 & 2.97 & 20.00 & 0.650 & 3.18 \\
 & V-JEPA 2 + OnlyAct & 20.59 & 0.670 & 3.53 & 20.72 & 0.680 & 3.68 \\
\rowcolor{TableStripe}
 & V-JEPA 2 + Ours & 20.19 & 0.674 & 3.48 & 20.38 & 0.692 & 3.64 \\
\midrule
Minecraft & DINOv2-L + OnlyAct & 22.99 & 0.527 & 2.47 & 23.03 & 0.606 & 3.08 \\
\rowcolor{TableStripe}
 & DINOv2-L + Ours & 22.39 & 0.807 & 5.48 & 22.71 & 0.719 & 5.04 \\
 & V-JEPA 2 + OnlyAct & 22.99 & 0.748 & 5.27 & 22.99 & 0.734 & 5.14 \\
\rowcolor{TableStripe}
 & V-JEPA 2 + Ours & 22.47 & 0.768 & 4.95 & 22.96 & 0.744 & 5.40 \\
\midrule
nuScenes & DINOv2-L + OnlyAct & 24.65 & 0.643 & 0.11 & 24.65 & 0.713 & 0.14 \\
\rowcolor{TableStripe}
 & DINOv2-L + Ours & 24.56 & 0.782 & 0.14 & 24.62 & 0.808 & 0.23 \\
 & V-JEPA 2 + OnlyAct & 24.65 & 0.698 & 0.11 & 24.66 & 0.715 & 0.16 \\
\rowcolor{TableStripe}
 & V-JEPA 2 + Ours & 24.56 & 0.755 & 0.18 & 24.61 & 0.757 & 0.20 \\
\bottomrule
\end{tabularx}
\end{table}

\paragraph{Effect of mapping-only updates.}
After 800 mapping updates, our method gets 698 more of 2,700 commands right than OnlyAct with DINOv2-L and 18 more with V-JEPA~2. For V-JEPA~2 with OnlyAct on DMLab, the inverse model recognizes 242 more turns after training. It mistakes 232 fewer turns for forward motion and 10 fewer for the opposite turn (Table~\ref{tab:turns}). On nuScenes, both V-JEPA~2 models lose rank correlation but improve Control.

\begin{table}[!ht]
\centering
\caption{\textbf{DMLab with fixed V-JEPA~2 generators.} We count correct and misclassified commands for 600 turns and 300 forward moves.}
\label{tab:turns}
\small
\setlength{\tabcolsep}{3pt}
\renewcommand{\arraystretch}{0.96}
\begin{tabularx}{\textwidth}{C{42pt}L*{2}{C{33pt}}C{36pt}C{57pt}C{56pt}C{44pt}C{34pt}}
\toprule
\rowcolor{TableHead}
 & & \multicolumn{3}{c}{\bfseries Correct turns} & \multicolumn{2}{c}{\bfseries Incorrect turns} & \multicolumn{2}{c}{\bfseries Correct} \\
\cmidrule(lr){3-5}\cmidrule(lr){6-7}\cmidrule(lr){8-9}
\rowcolor{TableHead}
\bfseries Updates & \bfseries Method & \bfseries Left & \bfseries Right & \bfseries Both & \bfseries As forward & \bfseries As opposite & \bfseries Forward & \bfseries Total \\
\midrule
0 & OnlyAct & 150 & 182 & 332 & 248 & 20 & 200 & 532 \\
\rowcolor{TableStripe}
 & Ours & 274 & 286 & 560 & 29 & 11 & 205 & 765 \\
\midrule
200 & OnlyAct & 270 & 278 & 548 & 41 & 11 & 203 & 751 \\
\rowcolor{TableStripe}
 & Ours & 283 & 286 & 569 & 21 & 10 & 216 & 785 \\
\midrule
800 & OnlyAct & 288 & 286 & 574 & 16 & 10 & 212 & 786 \\
\rowcolor{TableStripe}
 & Ours & 285 & 287 & 572 & 19 & 9 & 212 & 784 \\
\bottomrule
\end{tabularx}
\end{table}

\normalsize
\section{Qualitative Results}
\label{app:qual}
\small
\paragraph{Action direction and cross-game retrieval.}
For pairs from different scenes, we subtract the mean feature cosine for opposing actions from that for similar actions (Appendix~\ref{app:hparams}). This difference rises from 0.032 to 0.749 for DINOv2-L and from 0.200 to 0.769 for V-JEPA~2.

For Figure~\ref{fig:clusters}, we sample 300 distinct pairs per action from the TECO Minecraft clips~\citep{teco} used to initialize commands, and record all three actions from each of 300 starting views in ViZDoom~\citep{vizdoom} (\emph{My Way Home}). Both games use $20^\circ$ turns; Minecraft also includes a jump. For each pair, we retrieve its nearest neighbor in the other game by cosine similarity of the full 640-dimensional vectors (pooling both directions without the generator): accuracy rises from 36.3\% to 90.3\% for DINOv2-L and from 78.6\% to 93.6\% for V-JEPA~2.

\paragraph{Selecting examples.}
We inspected the videos and scores to select examples with visible landmarks and different directions of motion (Figures~\ref{fig:paired_dino} and~\ref{fig:full_rollouts}). Each pair comes from two recordings in the same dataset. The generator sees the target only through \emph{Start}. The rest of the target row shows how the recorded scene continued. Table~\ref{tab:encoder_transfer} evaluates 100 pairs from LIBERO, RLBench and SpatialVID. Table~\ref{tab:transfer_pairs} also includes the 40 nuScenes pairs.

\clearpage
\noindent\begin{minipage}{\textwidth}
    \captionsetup{type=figure}
    \centering
    \includegraphics[width=0.80\textwidth]{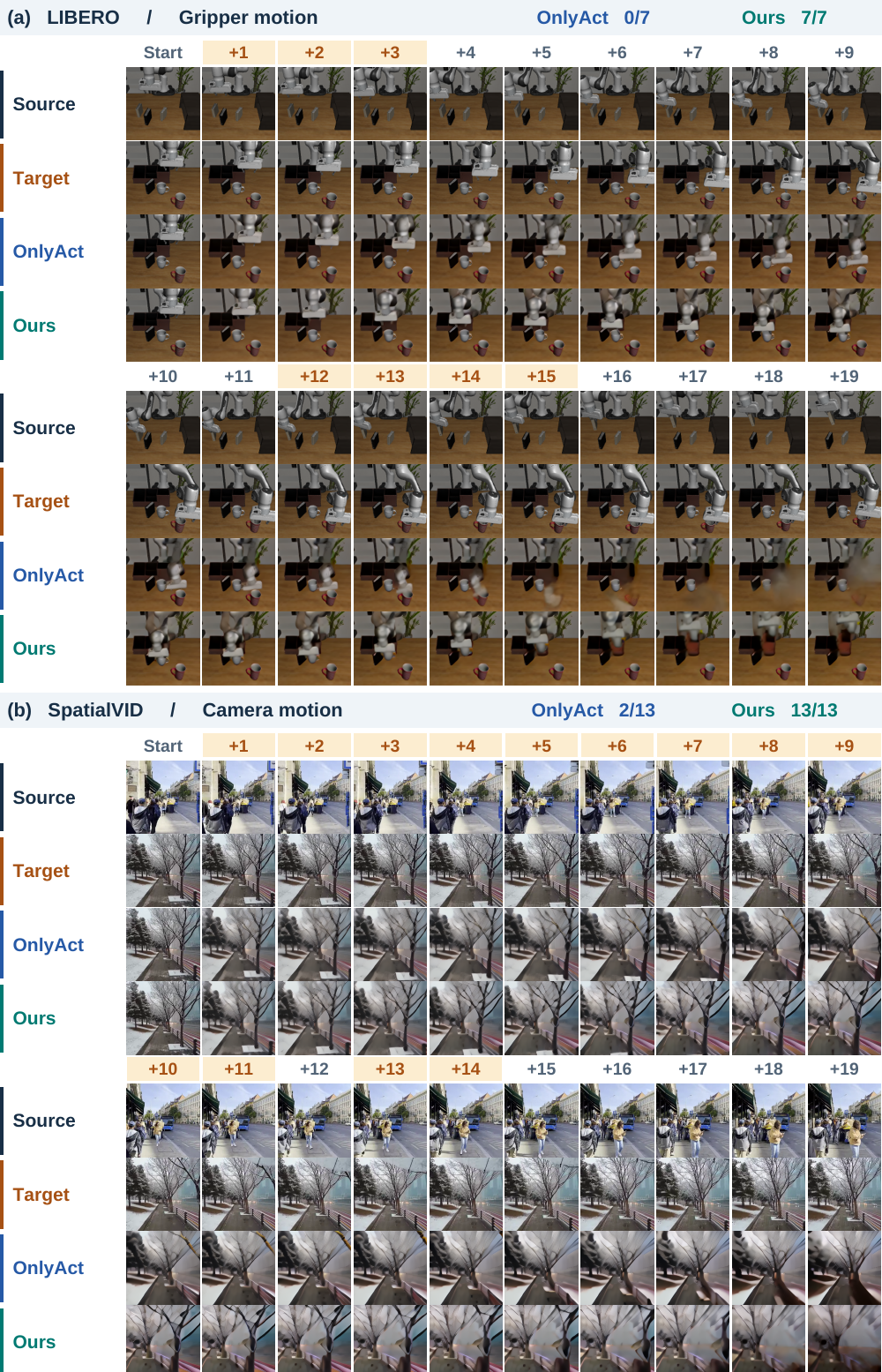}
    \caption{\textbf{All 19 predictions for panels (a) and (c) of Figure~\ref{fig:paired_dino}.} Read each example from left to right, continuing on the second strip at step 10. Shaded step numbers mark opposing motion in the two recordings. Fractions count how often each DINOv2-L model follows the source on those steps. Both models start from the same six target frames.}
    \label{fig:full_rollouts}
\end{minipage}

\end{document}